\pdfoutput=1
\documentclass[letterpaper]{article}
\usepackage{fastrebase}
\usepackage{times}
\usepackage{microtype}
\usepackage{amsmath,amssymb}
\usepackage{graphicx,wrapfig}
\usepackage{booktabs,multirow}
\usepackage{capt-of,float,placeins}
\usepackage[authoryear,round]{natbib}
\setcitestyle{citesep={;},aysep={,},yysep={;}}
\usepackage{xurl}
\usepackage[hidelinks]{hyperref}
\hypersetup{
  pdftitle={FastRebase: Online Low-Rank State Compression for Linear-Attention Decoding},
  pdfauthor={Sangheon Lee, Hyuk-Jae Lee},
  pdflang={en}
}

\floatstyle{ruled}
\newfloat{algorithm}{htbp}{loa}
\floatname{algorithm}{Algorithm}

\newcommand{\shortequal}{\mathrel{\mkern-2mu = \mkern-2mu}}
\newcommand{\shortapprox}{\mathrel{\mkern-2mu \approx \mkern-2mu}}

\title{FastRebase: Online Low-Rank State  \\
  Compression for Linear-Attention Decoding\thanks{An earlier version of this work was submitted to ICLR 2027 on September 9, 2026, and made publicly available on OpenReview on October 3, 2026: \url{https://openreview.net/forum?id=5XFt2nxGRB}.}}
\author{Sangheon Lee\thanks{\href{mailto:leetkdgjs@capp.snu.ac.kr}{leetkdgjs@capp.snu.ac.kr}} \\
  Department of Electrical and \\
  Computer Engineering \\
  Seoul National University \\
  Seoul, Republic of Korea
  \And
  Hyuk-Jae Lee \\
  Department of Electrical and \\
  Computer Engineering \\
  Seoul National University \\
  Seoul, Republic of Korea}
\date{}

\begin{document}
\maketitle

\begin{abstract}
Linear attention replaces the growing key--value cache of Transformers with a fixed-size recurrent state, but repeatedly accessing this state can still incur substantial memory traffic during batched decoding.
Low-rank approximation offers a natural way to reduce this cost.
However, maintaining such representations online is challenging due to the cost of repeated singular value decompositions (SVDs).
To address this, we introduce FastRebase, which selectively compresses recurrent states into a hybrid low-rank representation throughout inference without online SVDs.
Our key insight is that rank allocation and subspace tracking can be decoupled.
FastRebase uses decay-aware offline calibration to select heads for compression and determine their ranks.
Its hybrid state combines a low-rank history with a residual buffer of recent key--value associations, enabling periodic rebasing that amortizes the cost of subspace updates over multiple decoding steps.
At each rebase, FastRebase adapts the subspace to the input sequence using GPU-efficient projections and small-matrix solves.
We implement FastRebase with custom Triton kernels and evaluate it on four linear attention models spanning scalar decay, diagonal decay, and delta-rule transitions.
FastRebase reduces recurrent-state traffic by 67.1--86.8\% while closely matching the dense baselines in zero-shot accuracy, long-context perplexity, and retrieval accuracy.
At batch size 128 on an H100 GPU, the traffic reduction translates into 2.42--5.32$\times$ speedups for linear-attention recurrence and 1.49--2.39$\times$ for end-to-end decoding.
These benefits extend to the Qwen3.5-9B hybrid model, where FastRebase accelerates decoding while maintaining near-dense quality.
\end{abstract}

\section{Introduction}\label{sec:Introduction}

Autoregressive large language model (LLM) inference requires repeatedly accessing and updating context-dependent state. In Transformers \citep{vaswani2017attention}, this state is stored as a key--value (KV) cache whose size grows linearly with context length.
Linear attention models \citep{katharopoulos2020transformers} offer an attractive alternative: they summarize the context into a fixed-size recurrent state and therefore maintain a constant memory footprint with respect to context length. However, a fixed-size state is not necessarily inexpensive.
For each linear attention head with key dimension $d_k$ and value dimension $d_v$, the recurrent state $H_t$ is represented as a dense $d_k \times d_v$ matrix.
This state must be read, updated, and written back at every decoding step, incurring substantial memory traffic despite its constant size.
In throughput-oriented serving, where batching amortizes model-parameter traffic across many requests, recurrent-state accesses can become a dominant inference bottleneck.

Recent approaches reduce recurrent-state size through static modifications to the model structure, such as pruning the shared key--query dimension $d_k$ \citep{nazari2026key} or permanently removing entire linear attention heads based on their state statistics \citep{sun2026state}.
Aggressive pruning, however, can degrade model quality and may require recovery fine-tuning.
Other recent work reduces writes to the recurrent state by deferring dense-state updates \citep{zou2026kvbuffer, lin2026deltalog}.
However, the dense recurrent state itself remains uncompressed and must still be read at every decoding step.
We therefore ask a different question:
Can the evolving recurrent state of a pretrained linear attention model be maintained in a compact form throughout inference, without retraining or modifying the model itself?

The recurrent state of a linear attention head is formed by accumulating rank-one key--value associations under a structured state transition: $H_t \shortequal A_tH_{t-1}+k_tv_t^\top$.
In decay-based models, $A_t$ is typically scalar or diagonal \citep{sun2023retnet,yang2024gla}, whereas delta-rule models further incorporate rank-one erase or correction operators \citep{yang2024deltanet,yang2025gateddeltanet} into the transition.
By attenuating or overwriting previously stored associations, these transitions can limit the effective dimensionality of the accumulated state.
Consistent with this intuition, prior work shows that recurrent states in trained linear attention models often exhibit effective ranks
well below their maximum possible rank \citep{siems2025deltaproduct,sun2026state}.
This observation motivates maintaining the recurrent state in factorized form, $H_t \shortapprox U_tW_t^\top$, thereby reducing recurrent-state memory traffic and
allowing head outputs to be computed directly from the factors without materializing the dense state.

However, maintaining such a low-rank factorization online is challenging because the retained subspace must adapt to successive state updates.
The appropriate rank also varies substantially across heads, layers, and model families, so a uniform rank either over-provisions highly compressible states or provides insufficient capacity for states with higher effective rank.
A straightforward approach is therefore to jointly determine per-head ranks and their corresponding subspaces online using singular value decomposition (SVD).
Repeated SVDs, however, can outweigh the savings from the compact representation.
Even incremental SVD methods specialized for rank-one updates \citep{brand2002incremental,brand2006fast} require per-token basis orthogonalization and an SVD in a low-rank subspace.

Our key observation is that, for recurrent states, the two decisions underlying a low-rank approx\-imation---how many directions to retain and which subspace they should span---can be decoupled.
Specifically, we find that the rank required for each head can be determined offline and reused throughout inference, whereas using a fixed subspace substantially degrades model quality.
At runtime, the problem is therefore reduced to tracking a sequence-dependent subspace at the calibrated rank, rather than estimating both the rank and the subspace online.

To realize this separation, we propose FastRebase, which combines a hybrid low-rank state representation with periodic subspace updates.
We represent the state as $H_t \shortapprox U_tW_t^\top \mkern-2mu+\mkern-2mu K_t^\text{res}(V_t^\text{res})^\top$, storing older key--value associations in low-rank factors while retaining recent updates in a residual buffer.
This buffer not only delays truncation of strong contributions from recent tokens, but also amortizes the cost of subspace adaptation by folding multiple buffered updates into the low-rank history in a single subspace update, which we call a rebase.
Since the value-side basis $W_t$ remains unchanged between rebases, FastRebase recycles it as a warm start for each subspace update.
We exploit the structure of the hybrid state to reformulate this update in terms of GPU-efficient projections and small-matrix solves, eliminating costly online SVDs.

To determine the rank of each head offline, FastRebase considers both the energy distribution of its recurrent state and the persistence of truncation errors introduced at each rebase.
Using decay statistics collected during calibration, it assigns stricter energy-retention targets to heads with longer memory lengths, where truncation errors can accumulate over successive rebases.
FastRebase also selectively applies low-rank compression, leaving heads with high rank requirements uncompressed to avoid information loss from truncation and costly subspace updates with limited compression benefits.

We implement FastRebase with custom Triton kernels \citep{tillet2019triton} for the hybrid low-rank state representation and periodic rebasing.
We integrate it into models with scalar or diagonal decay, as well as models with delta-rule state transitions.
On four 1.3B linear attention models, FastRebase reduces recurrent-state memory traffic by 67.1--86.8\% while closely matching the dense baselines across language modeling, zero-shot evaluation, long-context extrapolation, and recall-intensive tasks.
At batch size 128, FastRebase achieves speedups of 2.42--5.32$\times$ for linear-attention recurrence and 1.49--2.39$\times$ for end-to-end decoding on an H100 GPU.
Compared with the static pruning and deferred-update baselines on GDN, FastRebase achieves lower recurrent-state traffic and higher end-to-end decoding speedups without additional training.
On Qwen3.5-9B, a larger hybrid model, FastRebase also accelerates end-to-end decoding while maintaining near-dense quality.

\section{Background and Motivation}\label{sec:Background}

\subsection{Linear Attention}
\label{sec:recurrent-linear-attention}

For a single linear attention head, let $q_t,k_t\in\mathbb{R}^{d_k}$ and $v_t\in\mathbb{R}^{d_v}$ denote the query, key, and value at token $t$.
Its linear recurrence and output computation can be written as
\begin{equation}
    H_t = A_t H_{t-1} + k_t v_t^\top,
    \qquad
    o_t^\top = q_t^\top H_t,
    \label{eq:background-linear-attention}
\end{equation}
where
$H_t\in\mathbb{R}^{d_k\times d_v}$ and $A_t\in\mathbb{R}^{d_k\times d_k}$ denote the recurrent state and state transition, respectively.
The transition $A_t$ determines how the previous state is transformed, while the rank-one term $k_t v_t^\top$ incorporates the current key--value association into the state.

Because linear attention represents the context using a fixed-size recurrent state, its memory capacity does not grow with context length \citep{schlag2021linear}.
To manage this finite memory, linear attention models employ structured state transitions that selectively forget or overwrite previously stored information.
Decay-based models use scalar or diagonal decay to attenuate historical information \citep{sun2023retnet,yang2024gla}, whereas delta-rule models modify stored key--value associations by erasing part of the existing mapping before writing the new association \citep{yang2024deltanet,yang2025gateddeltanet}.
These transitions can be written uniformly in the diagonal-plus-rank-one form
\begin{equation}
    A_t = D_t + b_t a_t^\top,
    \label{eq:background-dplr-transition}
\end{equation}
where $D_t$ is a scalar or diagonal decay operator and $b_ta_t^\top$ is an optional rank-one correction.
Decay-only models are represented by $b_ta_t^\top \shortequal 0$.

\subsection{Linear-Attention Recurrence under Batched Decoding}
\label{sec:batched-decoding-bottleneck}

\begin{wrapfigure}{r}{0.45\textwidth}
  \centering
  \vspace{-7pt}
  \includegraphics[width=\linewidth]{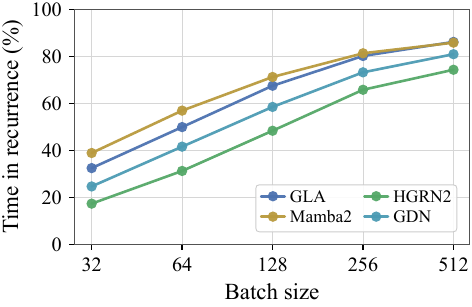}
  \vspace{-20pt}
  \caption{Fraction of decoding latency spent on linear-attention recurrence.}
  \vspace{-7pt}
  \label{fig:batched-decoding}
\end{wrapfigure}

To quantify the recurrence cost of linear attention during autoregressive generation, we profile per-token decoding latency across batch sizes for four 1.3B linear attention models on an H100 GPU.
Figure~\ref{fig:batched-decoding} shows that the linear-attention recurrence accounts for an increasing fraction of decoding latency as batch size grows, reaching 61\% on average at batch size 128.

This trend arises from the different scaling characteristics of the underlying operations.
Projection and feed-forward layers reuse their weights across sequences in a batch, amortizing the cost of weight accesses as the batch size increases.
In contrast, recurrent states are sequence-specific and cannot be shared across the batch, so the associated memory traffic scales with batch size.
As a result, linear-attention recurrence can dominate decoding latency at large batch sizes,
motivating a compressed representation of the recurrent state to reduce its memory traffic.

\subsection{Low-Rank Structure and Online Subspace Updates}
\label{sec:low-rank-motivation}

We next examine whether the recurrent state can be compressed using a low-rank representation.
For a recurrent state $H\in\mathbb{R}^{d_k\times d_v}$,
consider its singular value decomposition (SVD)
\begin{equation}
    H=L\Sigma R^\top,
    \qquad
    \sigma_1\geq\sigma_2\geq\cdots\geq0.
    \label{eq:background-svd}
\end{equation}
Truncating the SVD to its top $r$ singular components gives the best rank-$r$ approximation in Frobenius norm \citep{eckart1936approximation}.

We characterize the compressibility of a recurrent state using its normalized cumulative singular value energy ($c_H(r)$) and the corresponding $\eta$-energy rank ($r_\eta(H)$), defined as
\begin{equation}
    c_H(r)
    =
    \frac{\sum_{j=1}^{r}\sigma_j^2}
         {\sum_j\sigma_j^2},
    \qquad
    r_\eta(H)
    =
    \min\{r:c_H(r)\geq\eta\}.
    \label{eq:background-energy-rank}
\end{equation}

\begin{figure}[t]
    \centering
    \vspace{-5pt}
    \includegraphics[width=1.0\textwidth]{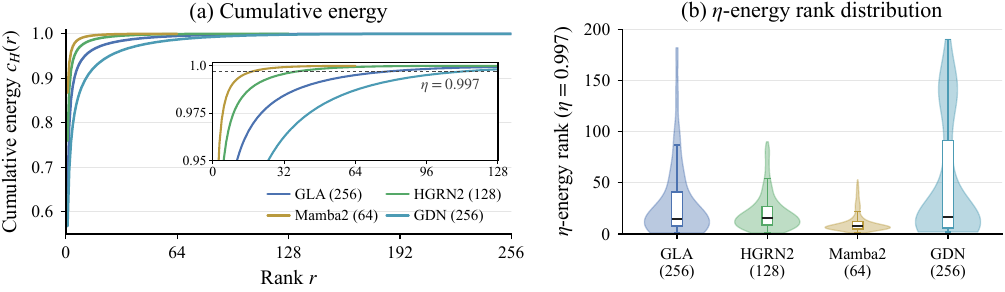}
    \vspace{-20pt}
    \caption{Low-rank structure and rank heterogeneity of recurrent states across layers and heads.
        (a) Per-model mean cumulative singular value energy.
        (b) Distribution of the $\eta$-energy rank at $\eta \shortequal 0.997$.
        Per-sequence cumulative-energy curves are averaged over 128 sequences sampled from WikiText-2 \citep{merity2017pointer}.
        Parenthesized values denote the rank limit $r_{\max} \shortequal \min(d_k,d_v)$.}
    \label{fig:state-rank-analysis}
\end{figure}

Figure~\ref{fig:state-rank-analysis}(a) shows that most of the singular value energy of recurrent states is concentrated in a small subset of singular directions, consistent with prior observations that recurrent states can have substantially lower effective rank \citep{siems2025deltaproduct,sun2026state}.
At the same energy-retention target $\eta$, however, the $\eta$-energy rank varies substantially across layers and heads, as shown in Figure~\ref{fig:state-rank-analysis}(b).
The varying rank requirements across heads suggest that uniform rank assignment is suboptimal, as it can over-provision lower-rank heads while under-provisioning higher-rank ones.

Beyond rank allocation, maintaining such a low-rank recurrent state online introduces a key challenge.
A natural approach for incorporating each rank-one association $k_t v_t^\top$ is to update the truncated SVD incrementally at every token.
Incremental SVD methods \citep{brand2002incremental,brand2006fast} avoid repeatedly decomposing the full $d_k\times d_v$ state, but still require an $(r+1)\times(r+1)$ SVD for each rank-one update.
The cost of such SVD-based subspace updates can offset the savings from the compact state representation (Section~\ref{sec:rebase-overhead}).

\section{Hybrid Low-Rank Recurrent States}\label{sec:HybridState}

\subsection{Hybrid State Representation}\label{sec:hybrid-state-repr}

FastRebase compresses the recurrent state of a linear attention head into a hybrid representation that combines low-rank factors for the compressed history with a residual buffer for the keys and values of recent tokens.
Given a target rank $r$, this hybrid representation approximates the recurrent state $H_t\in\mathbb{R}^{d_k\times d_v}$ as
\begin{equation}
    \widehat{H}_t = U_t W_t^\top
    + K_t^{\mathrm{res}}(V_t^{\mathrm{res}})^\top ,
    \label{eq:hybrid-state}
\end{equation}
where
$U_t \in \mathbb{R}^{d_k \times r}$ and
$W_t \in \mathbb{R}^{d_v \times r}$
are the key- and value-side factors of the rank-$r$ compressed history,
while
$K_t^{\mathrm{res}} \in \mathbb{R}^{d_k \times s_t}$ and
$V_t^{\mathrm{res}} \in \mathbb{R}^{d_v \times s_t}$ store the keys and values of $s_t$ recent tokens.
Because contributions from older tokens may have been attenuated by state decay or partially overwritten by delta-rule updates, recent contributions can remain relatively strong.
The residual buffer therefore keeps recent key--value associations uncompressed by retaining their keys and values.

The same residual buffer also enables periodic rebasing, in which multiple older associations are incorporated into the compressed history with a single subspace update.
Let $p$ denote the rebase interval and $\ell$ the number of most recent key--value associations retained after each rebase.
Since FastRebase accumulates $p$ new associations between rebases, the residual buffer contains $p+\ell$ associations before each rebase.
The rebase then partitions the buffer and updates the hybrid state to $\widehat H_t'$ as follows:
\begin{equation}
\begin{gathered}
    K_t^{\mathrm{res}}
    =
    \begin{bmatrix}
        K_t^{\mathrm{old}} & K_t^{\mathrm{keep}}
    \end{bmatrix},
    \qquad
    V_t^{\mathrm{res}}
    =
    \begin{bmatrix}
        V_t^{\mathrm{old}} & V_t^{\mathrm{keep}}
    \end{bmatrix}, \\
    U_t'(W_t')^\top
    \approx
    U_tW_t^\top
    +
    K_t^{\mathrm{old}}(V_t^{\mathrm{old}})^\top,
    \qquad
    \widehat H_t'
    =
    U_t'(W_t')^\top
    +
    K_t^{\mathrm{keep}}(V_t^{\mathrm{keep}})^\top ,
\end{gathered}
\label{eq:rebase-objective}
\end{equation}
where $U_t'$ and $W_t'$ denote the updated factors.
At each rebase, the older $p$ associations are folded into the compressed history, while the newest $\ell$ associations remain in the residual buffer.
This amortizes the cost of subspace adaptation over $p$ decoding steps.

\subsection{Linear-Attention Recurrence on Hybrid States}
\label{sec:hybrid-recurrence}

The linear-attention recurrence in \eqref{eq:background-linear-attention} preserves the hybrid representation between rebases.
Substituting \eqref{eq:hybrid-state} into this recurrence gives
\begin{equation}
    \widehat{H_t}
    = (A_{t}U_{t-1})W_{t-1}^{\top}
    + \begin{bmatrix}
        A_{t}K^{\mathrm{res}}_{t-1} & k_{t}
    \end{bmatrix}
    \begin{bmatrix}
        V^{\mathrm{res}}_{t-1} & v_{t}
    \end{bmatrix}^{\top}
    = U_t W_t^\top
    + K_t^{\mathrm{res}}(V_t^{\mathrm{res}})^\top .
    \label{eq:hybrid-recurrence}
\end{equation}
For the structured transition in \eqref{eq:background-dplr-transition}, the low-rank factors and residual buffer are updated as
\begin{equation}
\begin{aligned}
    U_t &= D_tU_{t-1} + b_t\bigl(a_t^\top U_{t-1}\bigr),
    &
    W_t &= W_{t-1},
    \\
    K_t^{\mathrm{res}}
    &=
    \begin{bmatrix}
        D_tK_{t-1}^{\mathrm{res}} + b_t\bigl(a_t^\top K_{t-1}^{\mathrm{res}}\bigr) & k_t
    \end{bmatrix},
    &
    V_t^{\mathrm{res}}
    &=
    \begin{bmatrix}
        V_{t-1}^{\mathrm{res}} & v_t
    \end{bmatrix}.
\end{aligned}
\label{eq:hybrid-state-update}
\end{equation}
The transition $A_t$ acts only on the key-side factor and the buffered keys, leaving the value-side factor and existing values in the buffer unchanged.
The new key and value are then appended to the residual buffer.
The hybrid-state update in \eqref{eq:hybrid-state-update} therefore introduces no additional approximation between rebases.
We further reduce memory writes to $U_t$ using lazy decay: decay factors are accumulated separately rather than applied to $U_t$ at every step (Appendix~\ref{app:hybrid_recurrence}).

The output of each head can also be computed directly from the hybrid state:
\begin{equation}
    \widehat{o}_t^\top
    = q_t^\top\widehat{H}_t
    = \bigl(q_t^\top U_t\bigr)W_t^\top
    + \bigl(q_t^\top K_t^{\mathrm{res}}\bigr)(V_t^{\mathrm{res}})^\top.
    \label{eq:hybrid-output}
\end{equation}
Thus, the primary benefit of the hybrid representation is that recurrent-state updates and output computation operate entirely on the low-rank factors and residual buffer without materializing the dense state.
This formulation also preserves the chunkwise structure used for parallel sequence processing in linear attention models \citep{yang2024gla, yang2024deltanet}.
Only the inter-chunk state computations are performed in factorized form using \eqref{eq:hybrid-state-update}--\eqref{eq:hybrid-output}, while intra-chunk computations remain unchanged.

With $s_t$ associations in the residual buffer, the hybrid state representation comprises $(r+s_t)(d_k+d_v)$ elements.
Because periodic rebasing ensures $s_t\leq p+\ell$ and the observed $\eta$-energy ranks of most heads are well below the corresponding rank limits (Figure~\ref{fig:state-rank-analysis}(b)), the resulting recurrent-state size of these heads is substantially smaller than that of a dense $d_k\times d_v$ state.
Consequently, during autoregressive decoding, the hybrid representation reduces recurrent-state memory traffic while also lowering the per-token arithmetic complexity from $O(d_kd_v)$ to $O((d_k+d_v)(r+s_t))$.
The remaining challenge is to perform periodic rebasing without offsetting these savings with subspace update overhead.

\section{FastRebase}
\label{sec:fast-rebase}

Rebasing involves two decisions: selecting per-head ranks and updating the corresponding subspaces to incorporate buffered associations.
We first formulate an adaptive-rank rebase that makes both decisions online by recomputing a basis for the dominant subspace, and then introduce Fast\-Rebase, which moves rank selection offline and recycles the value-side basis for online subspace updates.

\subsection{Adaptive-Rank Rebase}
\label{sec:adaptive-rank-rebase}

We maintain the value-side factor $W$ in~\eqref{eq:hybrid-state} with orthonormal columns, $W^\top W \shortequal I_r$.
Because the linear-attention recurrence leaves $W$ unchanged as in~\eqref{eq:hybrid-state-update}, $W$ remains orthonormal between rebases.
This orthonormality reduces the rebase problem to a small augmented factorization, akin to the low-dimensional augmentation used in incremental SVD~\citep{brand2002incremental,brand2006fast}.
Directly maintaining the recurrent state in the SVD form $H_t \shortequal L_t\Sigma_tR_t^\top$, however, would require reorthogonalizing the transformed left basis $A_tL_{t-1}$ at each state update.
We instead leave $U$ unconstrained, allowing the transition to be absorbed directly into $U$ while $W$ remains orthonormal.

We now derive the augmented factorization.
To fold $K^{\mathrm{old}}(V^{\mathrm{old}})^\top$ into the compressed history, we first project $V^{\mathrm{old}}$ onto the value-side subspace spanned by $W$ and compute the orthogonal residual:
\begin{equation}
    P = W^\top V^{\mathrm{old}},
    \qquad
    E = V^{\mathrm{old}} - WP.
    \label{eq:rebase-value-projection}
\end{equation}

Let $E \shortequal QR$ be a thin QR factorization. Substituting $V^{\mathrm{old}} \shortequal WP+QR$ into the rebase in~\eqref{eq:rebase-objective} yields
\begin{equation}
    UW^\top + K^{\mathrm{old}}(V^{\mathrm{old}})^\top
    = \left(U+K^{\mathrm{old}}P^\top\right)W^\top
    + K^{\mathrm{old}}R^\top Q^\top
    = MZ^\top,
    \label{eq:augmented-rebase}
\end{equation}
where the augmented factors are
$M \shortequal [U+K^{\mathrm{old}}P^\top \;\;\; K^{\mathrm{old}}R^\top]$
and
$Z \shortequal [W \;\;\; Q]$.

The adaptive-rank rebase requires an SVD of the merged history $MZ^\top$ to determine its $\eta$-energy rank and corresponding dominant value-side subspace.
Since $Z$ is orthonormal, the same nonzero singular values of the dense $d_k\times d_v$ matrix $MZ^\top$ can instead be computed from the smaller $d_k\times (r+p)$ matrix $M$.
We implement this SVD through the eigendecomposition of the $(r+p)\times (r+p)$ Gram matrix $M^\top M \shortequal T\Lambda T^\top$ and select the new $\eta$-energy rank $r'$ from the eigenvalues $\lambda_j \shortequal \sigma_j(M)^2$ using~\eqref{eq:background-energy-rank}.
Letting $T_{r'}$ contain the leading $r'$ eigenvectors, the rebased factors are
\begin{equation}
U' = MT_{r'},
\qquad
W' = ZT_{r'}.
\label{eq:rebased-factors}
\end{equation}

However, even for small $M$, the SVD remains inefficient on GPUs because it exposes limited parallelism and requires multiple synchronization steps.
Repeating this decomposition across layers and heads at each rebase therefore introduces considerable overhead throughout decoding (Section~\ref{sec:rebase-overhead}).

\subsection{FastRebase via Value-Subspace Recycling}
\label{sec:value-subspace-recycling}

FastRebase eliminates online SVD by decoupling rank selection from subspace adaptation.
For each compressed head, we use an offline-calibrated rank $r$ throughout inference while updating the value-side subspace online by recycling the current basis $W$.

Since $W$ remains unchanged between rebases and each rebase introduces at most
$p$ new value-side directions through $Q$, $W$ provides a natural warm start
for the next subspace update.
For the augmented factorization in~\eqref{eq:augmented-rebase}, FastRebase replaces the SVD of the merged history $MZ^\top$ with one-step subspace iteration initialized from $W$.
In the coordinates of $Z$, the current value-side basis $W$ is represented by $J \shortequal \bigl[\begin{smallmatrix}I_r\\0\end{smallmatrix}\bigr]$, where $W \shortequal ZJ$.
Defining $G \shortequal M^\top M$, the subspace update is
\begin{equation}
\Phi=\operatorname{orth}(GJ),
\label{eq:recycled-subspace}
\end{equation}
where $\operatorname{orth}(\cdot)$ denotes an orthonormal basis for the column space.
Using $W$ as a pivot, this update rotates the value-side subspace toward the
new directions in $Q$ to adapt it to the merged history.

To compute $\Phi$ without materializing the full Gram matrix $G$, FastRebase exploits the block structure of $M \shortequal [M_{\parallel}\;M_{\perp}]$ corresponding to $Z \shortequal [W\;Q]$.
When $M_{\parallel}^\top M_{\parallel}$ is nonsingular, an orthonormal basis for the column space of $GJ$ can instead be obtained by solving
\begin{equation}
\begin{gathered}
S\bigl(M_{\parallel}^\top M_{\parallel}\bigr)
=M_{\perp}^\top M_{\parallel},
\qquad
\Phi=\operatorname{orth}
\begin{bmatrix}
I_r\\
S
\end{bmatrix},\\
\text{where}\quad
M_{\parallel}=U+K^{\mathrm{old}}P^\top,
\qquad
M_{\perp}=K^{\mathrm{old}}R^\top.
\end{gathered}
\label{eq:recycle-solve}
\end{equation}
In practice, we add a small diagonal loading $\lambda I$ to $M_\parallel^\top M_\parallel$ when solving \eqref{eq:recycle-solve} to handle rank-deficient or ill-conditioned cases.
This block formulation also reduces the orthonormalization to an $r \times r$ Cholesky factorization of $I_r+S^\top S$, thereby enabling efficient normalization while avoiding the numerical sensitivity associated with forming $J^\top G^2J$.
Appendix~\ref{app:subspace_recycling} provides the derivation and implementation details.

Applying the subspace update $\Phi$ to the augmented factors yields
\begin{equation}
U'=M\Phi,
\qquad
W'=Z\Phi.
\label{eq:recycled-factors}
\end{equation}
Since both $Z$ and $\Phi$ have orthonormal columns, $W'$ remains an orthonormal rank-$r$ basis.

\subsection{Decay-Aware Rank Calibration and Selective Compression}
\label{sec:rank-calibration}

To obtain the per-head rank profile, including which heads to compress, we perform a one-time offline calibration using dense recurrent states and decay statistics of each head collected from a small set of $N$ sequences.
For head $h$, let $c_{h,n}(r)$ denote the normalized cumulative singular value energy of the state produced by calibration sequence $n$, as defined in~\eqref{eq:background-energy-rank}.
Given a head-specific energy-retention target $\eta_h$, we select the required rank for head $h$ as
\begin{equation}
\bar{c}_h(r)
=
\frac{1}{N}
\sum_{n=1}^{N}
c_{h,n}(r),
\qquad
r_h
=
\min \left\{
r : \bar{c}_h(r) \ge \eta_h
\right\}.
\label{eq:rank-calibration}
\end{equation}
We characterize how state energy is distributed across ranks by averaging the energy-retention curves across sequences rather than averaging the per-sequence $\eta_h$-energy ranks, so that rank selection directly targets the desired average energy retention.

To determine the per-head target $\eta_h$, we consider how long the error introduced at each rebase persists in each head.
Because this error propagates through subsequent state transitions, it persists longer in heads with weak decay and can accumulate over successive rebases.
FastRebase therefore sets energy-retention targets according to each head's memory length, estimated from its decay statistics.
For channel $c$ of head $h$, let $\bar g_{h,c}$ denote the log of the $c$-th diagonal entry of $D_t$, averaged over all calibration tokens.
We then estimate the effective memory length $\tau_h$ of head $h$ and set its energy-retention target $\eta_h$ as
\begin{equation}
\tau_h = \frac{1}{d_k}\sum_{c=1}^{d_k}\frac{1}{1-\exp(\bar g_{h,c})},
\qquad
\eta_h = 1-\frac{1}{\tau_h}.
\label{eq:decay-aware-target}
\end{equation}
This assigns stricter energy-retention targets to heads with longer memory lengths and more relaxed targets to those with shorter memory lengths.

However, as the required rank increases, the low-rank representation yields smaller savings in state traffic and incurs higher subspace update costs.
FastRebase therefore selectively applies low-rank compression to heads that can be compressed efficiently, i.e., those whose required ranks do not exceed a predefined cap.
Heads requiring higher ranks are kept uncompressed rather than truncated to the cap, which avoids the energy loss caused by truncation.
An uncompressed head corresponds to the hybrid representation in~\eqref{eq:hybrid-state} with $U$ set to the dense state at the last rebase and $W \shortequal I$.
Recent updates accumulate in the residual buffer, and each rebase merges all buffered associations into the dense state and clears the buffer.
As a result, uncompressed heads perform deferred updates to the dense state, as in KVBuffer and DeltaLog~\citep{zou2026kvbuffer,lin2026deltalog}.
In contrast, compressed heads reduce the state size itself through the hybrid low-rank representation and perform the recurrence directly on it, lowering both read and write traffic and the computational cost of the recurrence.

The recurrent states and subspaces obtained during calibration are discarded, while only the resulting rank profile is retained throughout inference.
Given the calibrated rank profile, FastRebase initializes the recurrent state directly in the hybrid representation.
Specifically, we set $U_0 \shortequal 0$ and $K_0^\mathrm{res} \shortequal V_0^\mathrm{res} \shortequal \varnothing$, while initializing $W_0$ as a random orthonormal basis with $r_h$ columns for compressed heads and as $I$ for uncompressed heads.
Because $U_0W_0^\top \shortequal 0$, the choice of initial basis has no effect on the initial recurrent state.
For compressed heads, this initialization allows inference to begin directly with the hybrid low-rank representation without materializing a dense recurrent state.

\section{Experiments}
\label{sec:experiments}

\paragraph{Models and Datasets.}
We evaluate FastRebase on four pretrained 1.3B linear attention models spanning scalar
or diagonal decay and delta-rule transitions: GLA \citep{yang2024gla}, HGRN2 \citep{qin2024hgrn2}, Mamba2 \citep{dao2024transformers}, and GatedDeltaNet (GDN) \citep{yang2025gateddeltanet}.
To assess whether the compact recurrent-state representation preserves model quality, we report language-modeling perplexity on WikiText-2 \citep{merity2017pointer} and zero-shot accuracy on seven downstream tasks (Appendix~\ref{app:experimental_details}).
We further examine how FastRebase affects long-context behavior on 16K-token sequences sampled from PG-19 \citep{rae2020compressive} and retrieval accuracy on six recall-intensive tasks \citep{arora2024just}.

\paragraph{FastRebase Implementation.}
We implement FastRebase on top of Flash Linear Attention (FLA) \citep{yang2024fla}, with custom Triton kernels for the hybrid-state recurrence and periodic rebasing via value-subspace recycling.
For performance evaluation, we use the dense FLA implementations as baselines.
Unless otherwise specified, we calibrate the rank profile with the per-head targets $\eta_h$ (Section~\ref{sec:rank-calibration}) using 128 sequences of 2,048 tokens sampled from the WikiText-2 training split.
We use a rank floor of 4 and set the rank cap to half the corresponding rank limit, up to a maximum of 96.
Heads whose required ranks exceed the cap are kept uncompressed.
We retain $\ell \shortequal 4$ recent associations for compressed heads and use a rebase interval of $p \shortequal 16$.

\subsection{Model Quality under Periodic Rebasing}
\label{sec:eval_adaptive_rebase}

\paragraph{Comparison Setup.}
To examine whether FastRebase preserves model quality, we compare it with both the dense baselines and the adaptive-rank rebase (AdaptiveRebase) described in Section~\ref{sec:adaptive-rank-rebase}.
At each rebase, AdaptiveRebase performs an online SVD and selects the $\eta$-energy rank of each head using an energy-retention target $\eta$ shared across all heads.
We further conduct an ablation study on the effects of offline rank calibration and online subspace adaptation.
Appendix~\ref{app:experimental_details} provides details on the AdaptiveRebase configuration and the ablation settings.

\paragraph{Quality Preservation.}
Table~\ref{tab:fastrebase_ablation} shows that AdaptiveRebase consistently preserves near-dense quality across the four models.
Starting from AdaptiveRebase, we replace online $\eta$-energy rank selection with the rank profile calibrated offline at $\eta \shortequal 0.997$, while retaining the SVD-based subspace update.
At 2,048 tokens, the mean rank of the low-rank factors is 23.1 under AdaptiveRebase and 24.1 with the offline-calibrated rank profile.
This change has negligible effect on either average zero-shot accuracy or WikiText-2 perplexity.
Next, we replace the online SVD with a fixed value-side basis computed from the calibration states (Appendix~\ref{app:experimental_details}).
This substantially degrades performance on both metrics.
In contrast, using the same rank profile, value-subspace recycling (Section~\ref{sec:value-subspace-recycling}) closely matches the quality of AdaptiveRebase.
These results support our key observation that rank allocation can be moved offline while the corresponding subspace must adapt to each sequence at runtime.
Finally, FastRebase adds decay-aware per-head targets and selective compression (Section~\ref{sec:rank-calibration}) to the subspace-recycling variant, maintaining or reducing perplexity on all four models with small changes in accuracy.
Overall, FastRebase preserves near-dense quality across the four models.
We further analyze the effects of decay-aware targets and selective compression on recall-intensive tasks in Appendix~\ref{app:selective_perhead}.

\begin{table*}[t]
\vspace{-15pt}
\caption{Quality comparison and ablation of FastRebase.
Ppl and Acc. denote WikiText-2 perplexity and zero-shot accuracy averaged over the seven tasks, respectively.}
\label{tab:fastrebase_ablation}
\begin{center}
\small
\setlength{\tabcolsep}{3.0pt}
\begin{tabular}{lcccccccc}
\toprule
& \multicolumn{2}{c}{GLA}
& \multicolumn{2}{c}{HGRN2}
& \multicolumn{2}{c}{Mamba2}
& \multicolumn{2}{c}{GDN} \\
\cmidrule(lr){2-3}
\cmidrule(lr){4-5}
\cmidrule(lr){6-7}
\cmidrule(lr){8-9}
Method
& ppl $\downarrow$ & Acc. $\uparrow$
& ppl $\downarrow$ & Acc. $\uparrow$
& ppl $\downarrow$ & Acc. $\uparrow$
& ppl $\downarrow$ & Acc. $\uparrow$ \\
\midrule
Dense
& 17.69 & 50.49
& 16.97 & 52.41
& 13.19 & 59.45
& 16.83 & 59.59 \\
\midrule
AdaptiveRebase
& 17.77 & 50.34
& 17.24 & 52.23
& 13.36 & 59.36
& 16.92 & 59.56 \\
\hspace{0.75em} + Rank calibration
& 17.76 & 50.46
& 17.15 & 52.23
& 13.29 & 59.41
& 16.88 & 59.64 \\
\hspace{1.5em} + Fixed subspace
& 26.26 & 43.79
& 21.64 & 46.44
& 17.38 & 51.49
& 19.57 & 54.41 \\
\hspace{1.5em} + Subspace recycling
& 17.78 & 50.47
& 17.25 & 52.14
& 13.33 & 59.38
& 16.91 & 59.71 \\
\midrule
FastRebase
& 17.78 & 50.26
& 17.22 & 52.16
& 13.25 & 59.45
& 16.85 & 59.75 \\
\bottomrule
\end{tabular}
\end{center}
\vspace{-7pt}
\end{table*}

\subsection{Rebase Overhead and Decoding Speedup}
\label{sec:rebase-overhead}

\begin{wraptable}{r}{0.49\columnwidth}
\vspace{-18pt}
\caption{AdaptiveRebase latency relative to dense baselines on an H100 GPU.
Rebase latency is normalized to dense-state recurrence.}
\label{tab:exact_ro_cost}
\begin{center}
\small
\setlength{\tabcolsep}{3.5pt}
\begin{tabular}{lrr@{\hspace{8pt}\vrule width 0.1pt\hspace{4pt}}r}
\toprule
Model &
\multicolumn{1}{c}{
  \begin{tabular}[c]{@{}c@{}}
  Hybrid-state \\
  recurrence
  \end{tabular}
} &
\multicolumn{1}{c@{\hspace{8pt}\vrule width 0.1pt\hspace{4pt}}}{
  \begin{tabular}[c]{@{}c@{}}
  Adaptive-$r$\\
  rebase
  \end{tabular}
} &
\multicolumn{1}{c}{
  \begin{tabular}[c]{@{}c@{}}
  Full\\
  decode
  \end{tabular}
} \\
\midrule
GLA      & 0.14$\times$ & 0.76$\times$ & 0.91$\times$ \\
HGRN2    & 0.33$\times$ & 3.39$\times$ & 2.39$\times$ \\
Mamba2   & 0.27$\times$ & 2.40$\times$ & 2.20$\times$ \\
GDN      & 0.37$\times$ & 1.73$\times$ & 1.65$\times$ \\
\bottomrule
\end{tabular}
\end{center}
\vspace{-8pt}
\end{wraptable}

\paragraph{AdaptiveRebase Overhead.}
Although AdaptiveRebase and FastRebase achieve similar quality in Table~\ref{tab:fastrebase_ablation}, they update the subspace differently at each rebase.
AdaptiveRebase implements its online SVD with cuSOLVER's batched \texttt{gesvda}.
Table~\ref{tab:exact_ro_cost} reports relative latency for 64 decoding steps after a 1,024-token prefill at batch size 128 on an H100 GPU.
The hybrid state reduces linear-attention recurrence latency to 0.14--0.37$\times$ that of the dense baseline.
However, even with a rebase interval of $p \shortequal 16$, adaptive-rank rebasing incurs 0.76--3.39$\times$ the latency of the dense-state recurrence over the same decoding steps, largely offsetting or outweighing these savings.
As a result, total decoding latency is 0.91--2.39$\times$ that of the dense baseline, with slowdowns in three of the four models.
More detailed results in Appendix~\ref{app:performance_results} show that the SVD accounts for most of the rebase overhead.
These results highlight the importance of lowering rebase overhead to translate the recurrence savings of the hybrid representation into practical decoding speedups.

\begin{figure}[h]
\vspace{-10pt}
\centering
\begin{minipage}[t]{0.53\textwidth}
\vspace{0pt}
\centering
\captionof{table}{FastRebase state traffic and speed\-ups relative to the dense baselines on an H100 GPU.}
\label{tab:systems_b128}
\vspace{8pt}
\small
\setlength{\tabcolsep}{2.7pt}
\renewcommand{\arraystretch}{1.25}
\begin{tabular}{lcccc}
\toprule
\multirow{2}{*}{\raisebox{-0.6ex}{Model}}
& \multirow{2}{*}{
  \raisebox{-1.8ex}{
    \begin{tabular}[c]{@{}c@{}}
    State \\
    traffic
    \end{tabular}
  }}
& \multicolumn{2}{c}{Recurrence speedup}
& \multirow{2}{*}{
  \raisebox{-1.8ex}{
    \begin{tabular}[c]{@{}c@{}}
    Decode \\
    speedup
    \end{tabular}
  }} \\
\cmidrule(lr){3-4}
&
&
w/o rebase
&
w/ rebase
&
\\
\midrule
GLA      & 13.2\% & 7.53$\times$ & 5.32$\times$ & 2.39$\times$ \\
HGRN2    & 29.0\% & 3.73$\times$ & 2.42$\times$ & 1.49$\times$ \\
Mamba2   & 32.9\% & 4.32$\times$ & 2.72$\times$ & 1.88$\times$ \\
GDN      & 22.7\% & 3.52$\times$ & 2.81$\times$ & 1.70$\times$ \\
\bottomrule
\end{tabular}
\end{minipage}
\hfill
\begin{minipage}[t]{0.45\textwidth}
\vspace{0pt}
\centering
\vspace{10pt}
\includegraphics[width=0.94\linewidth]{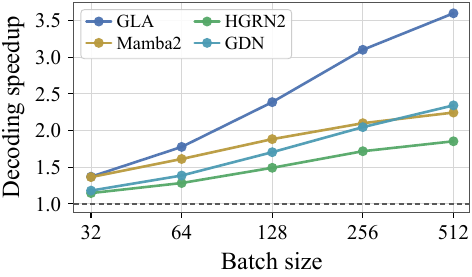}
\vspace{-10pt}
\captionof{figure}{FastRebase end-to-end decoding speedup across batch sizes on an H100 GPU.}
\label{fig:systems_scaling}
\end{minipage}
\vspace{-5pt}
\end{figure}

\paragraph{FastRebase Speedup.}
We next evaluate the decoding performance of FastRebase, which eliminates the online SVD from rebasing.
Table~\ref{tab:systems_b128} reports the analytical recurrent-state traffic and the measured speedups over the dense FLA implementations for both linear-attention recurrence and end-to-end decoding at batch size 128.
For end-to-end decoding, we capture both FastRebase and the dense baseline using CUDA Graphs and measure their performance over 256 decoding steps.
Across all four models, FastRebase reduces recurrent-state traffic by 67.1--86.8\% and achieves a 3.52--7.53$\times$ speedup for the recurrence excluding rebase overhead.
Because GPU-efficient value-subspace recycling (Section~\ref{sec:value-subspace-recycling}) and selective compression (Section~\ref{sec:rank-calibration}) keep this overhead small, FastRebase retains a 2.42--5.32$\times$ recurrence speedup even with periodic rebasing.
Overall, FastRebase achieves a 1.49--2.39$\times$ end-to-end decoding speedup.
Figure~\ref{fig:systems_scaling} further shows that the end-to-end benefit increases with batch size, as linear-attention recurrence accounts for a larger fraction of decoding time.
Detailed batch-wise results are provided in Appendix~\ref{app:performance_results}.

\subsection{Long-Context and Recall-Intensive Evaluation}
\label{sec:eval_long_and_recall}

\begin{figure*}[h]
\centering
\vspace{-5pt}
\includegraphics[width=1.00\linewidth]{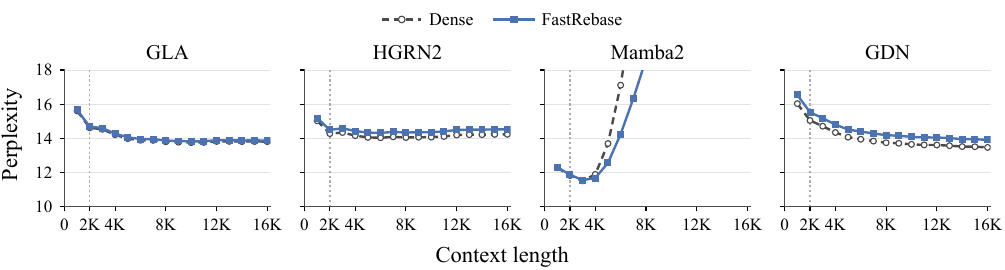}
\vspace{-5pt}
\caption{Context-length extrapolation on 64 sequences of 16K tokens from PG-19.}
\vspace{-5pt}
\label{fig:pg19_cumulative}
\end{figure*}

\paragraph{Long-Context Extrapolation.}
We evaluate pretrained checkpoints with a 2K-token training context (Appendix~\ref{app:experimental_details}).
To examine whether FastRebase preserves their long-context extrapolation
behavior, we evaluate perplexity on PG-19 at context lengths up to 16K tokens.
As shown in Figure~\ref{fig:pg19_cumulative}, FastRebase increases perplexity by at most 3.3\% over the dense baselines across all models and context lengths.
For Mamba2, the dense baseline exhibits a sharp increase in perplexity beyond the 2K training context, as previously reported for the official checkpoints \citep{buitrago2025}.
Prior work has attributed this length-generalization failure to state overparameterization relative to the training context \citep{chen2025stuffedmamba}.
FastRebase delays this degradation, suggesting that periodic low-rank compression may act as an implicit regularizer on the recurrent state.
Overall, FastRebase preserves model quality under context-length extrapolation relative to the dense baselines.

\paragraph{Recall-Intensive Tasks.}
\begin{wraptable}{r}{0.535\columnwidth}
\vspace{-16pt}
\caption{Average accuracy on six recall-intensive tasks with a 2K-token context.}
\label{tab:retrieval_2k}
\begin{center}
\small
\setlength{\tabcolsep}{3.0pt}
\begin{tabular}{lcccc}
\toprule
Method & GLA & HGRN2\kern-0.25em & Mamba2\kern-0.4em & GDN \\
\midrule
Dense      & 31.22 & 26.98 & 39.68 & 37.45 \\
FastRebase & 30.66 & 26.80 & 39.31 & 37.54 \\
\bottomrule
\end{tabular}
\vspace{-10pt}
\end{center}
\end{wraptable}

Recall-intensive tasks require accurate retrieval of specific information from the input context and can therefore be sensitive to information loss from state compression \citep{arora2024simple}.
To examine how the hybrid representation and periodic rebasing affect retrieval accuracy, we evaluate FastRebase on six such tasks \citep{arora2024just} with a 2K-token context.
As reported in Table~\ref{tab:retrieval_2k}, FastRebase maintains average accuracy within 0.6 percentage points of the dense baselines on all four models.
This indicates that FastRebase can preserve the information required for retrieval despite repeated rebasing.
Detailed per-task results are provided in Appendix~\ref{app:quality_results}.

\subsection{Comparison with Existing Methods}
\label{sec:eval_prior}

\paragraph{Baselines.}
We compare FastRebase with two types of existing methods that reduce the cost of recurrent states.
Deferred-update methods, such as KVBuffer and DeltaLog~\citep{zou2026kvbuffer,lin2026deltalog}, maintain the dense recurrent state and reduce its write cost by deferring state updates.
Both methods compute the same state update for GDN and differ in how deferred updates are merged; we compare against DeltaLog, which fuses the merge into the recurrence kernel (Appendix~\ref{app:experimental_details}).
In contrast, DRRQR statically prunes state channels \citep{nazari2026key}.
We report results for 25\% and 50\% channel pruning after recovery fine-tuning (RFT), using the official implementation \citep{nazari2026drrqrcode}.
Since both baselines have been evaluated on the GDN architecture, we compare model quality, recurrent-state traffic, and end-to-end decoding performance on GDN 1.3B.

\paragraph{Results.}
As shown in Table~\ref{tab:prior_comparison}, DeltaLog reduces recurrent-state traffic only to 56.4\% of the dense baseline, as it must read the dense state at every decoding step.
In contrast, FastRebase compresses the state itself to reduce both read and write traffic, lowering the total recurrent-state traffic to 22.7\%.
As a result, FastRebase achieves higher decoding speedups than DeltaLog, reaching 1.70$\times$ and 2.34$\times$ at batch sizes 128 and 512, respectively.
DRRQR exhibits lower quality than the dense baseline even after RFT, with particularly large drops in recall accuracy.
Its recurrent-state traffic is 75\% and 50\% of the dense baseline for the two pruning ratios, with decoding speedups of 1.13--1.56$\times$.
Overall, FastRebase preserves near-dense quality without additional training while achieving lower state traffic and higher end-to-end decoding speedups than both baselines.

\begin{table*}[h]
\vspace{-10pt}
\caption{Comparison with DeltaLog and DRRQR on GDN 1.3B.
DeltaLog computes the same recurrence as the dense baseline.
Wiki and $B$ denote WikiText-2 and batch size, respectively.}
\label{tab:prior_comparison}
\begin{center}
\small
\setlength{\tabcolsep}{6pt}
\renewcommand{\arraystretch}{1.04}
\begin{tabular}{lcccccc}
\toprule
\multirow{2}{*}{\raisebox{-0.8ex}{Method}}
& Wiki
& Zero-shot
& Recall
& State
& \multicolumn{2}{c}{Decode speedup} \\
\cmidrule(lr){6-7}
& ppl $\downarrow$ & acc.\ $\uparrow$ & acc.\ $\uparrow$ & traffic $\downarrow$ & $B$=128 & $B$=512 \\
\midrule
Dense      & 16.83 & 59.59 & 37.45 & 100\%  & 1.00$\times$ & 1.00$\times$ \\
\midrule
DeltaLog   & \multicolumn{3}{c}{\emph{Same as dense}} & 56.4\% & 1.36$\times$ & 1.52$\times$ \\
DRRQR 25\% & 17.03 & 59.30 & 34.27 & 75\%   & 1.13$\times$ & 1.19$\times$ \\
DRRQR 50\% & 17.47 & 58.60 & 30.44 & 50\%   & 1.42$\times$ & 1.56$\times$ \\
\midrule
FastRebase & 16.85 & 59.75 & 37.54 & 22.7\% & 1.70$\times$ & 2.34$\times$ \\
\bottomrule
\end{tabular}
\end{center}
\vspace{-10pt}
\end{table*}

\subsection{Scaling to a Large Hybrid Model}
\label{sec:eval_hybrid}

\begin{wraptable}{r}{0.55\columnwidth}
\vspace{-20pt}
\caption{Quality evaluation on Qwen3.5-9B. Wiki denotes WikiText-2.}
\label{tab:qwen35}
\begin{center}
\small
\setlength{\tabcolsep}{3.0pt}
\begin{tabular}{lccccc}
\toprule
\multirow{2}{*}{Method}
& Wiki
& Zero-shot\kern-0.25em
& Recall
& RULER
& LongBench\kern-0.45em \\
& ppl $\downarrow$
& acc. $\uparrow$
& acc. $\uparrow$
& 16K $\uparrow$
& 32K $\uparrow$ \\
\midrule
Dense
& 9.84 & 75.24 & 59.35 & 93.86 & 51.72 \\
FastRebase\kern-0.25em
& 9.88 & 75.22 & 59.05 & 93.52 & 51.82 \\
\bottomrule
\end{tabular}
\end{center}
\vspace{-10pt}
\end{wraptable}

To evaluate whether FastRebase preserves model quality and accelerates decoding in a larger hybrid model, we apply it to the GDN layers of Qwen3.5-9B-Base~\citep{qwen2026qwen35}, which interleaves GDN and softmax attention layers.
We use the same rank calibration procedure as for the 1.3B models.
Since Qwen3.5-9B supports long contexts, we additionally evaluate it on RULER~\citep{hsieh2024ruler} and the 14 non-synthetic English tasks of LongBench~\citep{bai2024longbench} with maximum context lengths of 16K and 32K tokens, respectively.
As shown in Table~\ref{tab:qwen35}, FastRebase maintains near-dense quality on all metrics.
We also measure decoding performance on an H100 GPU over 256 decoding steps after a 1,024-token prefill.
FastRebase achieves end-to-end decoding speedups of 1.19$\times$ and 1.30$\times$ at batch sizes 128 and 512, respectively.
GDN recurrence accounts for 31\% of the dense baseline's total decoding time at batch size 128, so costs outside the recurrence limit the overall speedup.
Nevertheless, FastRebase provides practical end-to-end decoding gains in a larger hybrid model while preserving model quality.

\section{Discussion}
\label{sec:discussion}

\paragraph{Target Regime.}
FastRebase targets batched decoding in throughput-oriented serving.
Modern LLM serving systems batch many concurrent requests during decoding to achieve high throughput~\citep{kwon2023efficient,zheng2024sglang}.
Linear attention is particularly well suited to serving such concurrent requests because it maintains a fixed-size state per sequence, independent of context length.
In this regime, the cost of accessing model weights is amortized across sequences in the batch, whereas the cost of accessing recurrent states scales with the number of sequences.
Linear-attention recurrence therefore accounts for a larger fraction of decoding latency as batch size increases (Section~\ref{sec:batched-decoding-bottleneck}), and FastRebase directly reduces this cost.
Accordingly, the end-to-end speedup increases with batch size, reaching 1.85--3.60$\times$ at batch size 512 (Table~\ref{tab:batchwise}).

\paragraph{Models without Explicit Decay.}
FastRebase estimates each head's memory length from its decay statistics and assigns stricter energy-retention targets to heads with longer memory lengths to account for the persistence of truncation errors (Section~\ref{sec:rank-calibration}).
To assess compression efficiency in the absence of explicit decay, we apply FastRebase to the 1.3B DeltaNet model~\citep{yang2024deltanet}.
For rank calibration, we estimate an effective decay from the fraction of state energy retained by its erase operator.
With the resulting rank profile, FastRebase compresses only 22\% of the heads, and the total state size including the residual buffer reaches 106.5\% of the dense baseline.
This is because most heads are estimated to have long memory lengths and are therefore assigned high energy-retention targets, causing many heads to require ranks above the cap.
The long memory lengths estimated for DeltaNet are consistent with the observation that the delta rule alone has difficulty quickly erasing outdated information~\citep{yang2025gateddeltanet}.
For GDN, which uses the same delta rule but incorporates an explicit decay gate, FastRebase compresses 77\% of the heads and reduces the state size to 37.7\% of the dense baseline (Table~\ref{tab:rank_profile_state}).
This contrast suggests that DeltaNet's limited compression efficiency is associated with the absence of explicit decay and is not inherent to the delta rule itself.
Recent hybrid models, including Qwen3.5-9B evaluated in Section~\ref{sec:eval_hybrid}, also incorporate explicit decay in their delta-rule layers~\citep{qwen2026qwen35,kimi2025linear}.

\paragraph{Asynchronous Rebasing.}
For compressed heads, retaining the most recent $\ell$ associations in the residual buffer preserves the contributions of recent tokens (Section~\ref{sec:hybrid-state-repr}) and also offers an opportunity to hide rebasing overhead by overlapping it with decoding.
In our current implementation, rebasing is performed synchronously after the recurrence every $p$ decoding steps, merging the oldest $p$ of the $p+\ell$ buffered associations into the low-rank history.
Since only these oldest $p$ associations are merged, rebasing could begin when the buffer contains $p$ associations, while decoding continues for another $\ell$ steps using the existing factors and residual buffer before incorporating the rebase result.
This $\ell$-step asynchronous window could allow periodic rebasing to overlap with subsequent recurrence computation by offloading either operation to the CPU or another accelerator.
We leave exploring the performance benefits of such asynchronous execution to future work.

\section{Conclusion}
\label{sec:conclusion}

We introduce FastRebase, which accelerates linear-attention decoding by selectively compressing recurrent states into a hybrid low-rank representation throughout inference.
FastRebase decouples rank allocation from subspace tracking by combining decay-aware offline rank calibration with online value-subspace recycling, thereby eliminating costly online SVDs.
A residual buffer for recent associations further amortizes the cost of subspace adaptation through periodic rebasing.
Across four pretrained 1.3B linear attention models spanning decay-based and delta-rule transitions, FastRebase reduces recurrent-state traffic by 67.1--86.8\% while closely matching the dense baselines in zero-shot accuracy, long-context perplexity, and retrieval accuracy.
At batch size 128, this reduction translates into speedups of up to 5.32$\times$ for linear-attention recurrence and up to 2.39$\times$ for end-to-end decoding on an H100 GPU.
These benefits extend to the Qwen3.5-9B hybrid model, where FastRebase accelerates decoding while maintaining near-dense quality.
Overall, these results demonstrate that online low-rank compression of linear-attention recurrent states can deliver practical end-to-end decoding speedups when sequence-dependent subspace adaptation is performed efficiently.

\clearpage
\pdfbookmark[1]{References}{references}

\clearpage
\appendix
\section{Additional Details of FastRebase}
\label{app:fastrebase_detail}

\subsection{Hybrid-State Recurrence and Lazy Decay}
\label{app:hybrid_recurrence}
Section~\ref{sec:hybrid-recurrence} shows that the hybrid representation is preserved by the linear-attention recurrence between rebases.
Here, we provide additional details on the factorized recurrence for the evaluated models, including the implementation of delta-rule corrections and the lazy-decay scheme that reduces memory writes to the key-side factor $U_t$. These implementation details introduce no additional approximation beyond the periodic rebases.

\paragraph{Hybrid-State Recurrence.}
The diagonal-plus-rank-one transition $A_t \shortequal D_t+b_ta_t^\top$ in \eqref{eq:background-dplr-transition} leaves \(W_{t-1}\) and the existing buffered values $V_{t-1}^{\mathrm{res}}$ unchanged while transforming \(U_{t-1}\) and the buffered keys $K_{t-1}^{\mathrm{res}}$ as in~\eqref{eq:hybrid-state-update}.
The current key--value pair is then appended to the residual buffer.
For decay-only models, where \(b_ta_t^\top \shortequal 0\), this reduces to applying the scalar or diagonal decay $D_t$ to \(U_{t-1}\) and $K_{t-1}^{\mathrm{res}}$.
In contrast, delta-rule models additionally apply the rank-one correction \(b_ta_t^\top\), which erases part of the previously stored associations before the current association is written.

\paragraph{Delta-Rule Specialization.}
In GDN, the delta-rule update writes the correction along the same key direction as the new association. Specifically, \(b_t \shortequal k_t\) in \eqref{eq:background-linear-attention}--\eqref{eq:background-dplr-transition}.
The state update can therefore be rewritten as
\begin{equation}
\begin{aligned}
H_t
&= (D_t + k_t a_t^\top) H_{t-1} + k_t v_t^\top \\
&= D_t H_{t-1}
 + k_t \bigl(a_t^\top H_{t-1} + v_t^\top\bigr) \\
&= D_t H_{t-1} + k_t \widetilde v_t^\top,
\qquad
\text{where }\; \widetilde v_t
= v_t + H_{t-1}^\top a_t .
\end{aligned}
\label{eq:delta-value-correction}
\end{equation}

The corrected value $\tilde{v}_t$ corresponds to the pseudo-value used in DeltaNet~\citep{yang2024deltanet} and can be computed directly from the hybrid representation as
\begin{equation}
\widetilde v_t
=
v_t
+ W_{t-1}(U_{t-1}^\top a_t)
+ V_{t-1}^{\mathrm{res}}
  \bigl((K_{t-1}^{\mathrm{res}})^\top a_t\bigr).
\label{eq:delta-value-correction-factorized}
\end{equation}
The recurrence then becomes
\begin{equation}
\begin{aligned}
U_t &= D_t U_{t-1},
& W_t &= W_{t-1}, \\
K_t^{\mathrm{res}}
&=
\left[D_t K_{t-1}^{\mathrm{res}}\;\; k_t\right],
&
V_t^{\mathrm{res}}
&=
\left[V_{t-1}^{\mathrm{res}}\;\; \widetilde v_t\right].
\label{eq:delta-factorized-update}
\end{aligned}
\end{equation}
In this form, the rank-one correction is absorbed into the value of the newly appended association.
Decay-only and delta-rule models therefore share the same hybrid-state update form: the existing value-side components remain unchanged, while only the decay \(D_t\) is applied to \(U_{t-1}\) and $K_{t-1}^{\mathrm{res}}$.

\paragraph{Lazy Decay.}
We further reduce memory writes to \(U_t\) by accumulating the decay factors separately rather than applying \(D_t\) to \(U_t\) at every step.
Let \(t_{\mathrm{rb}}\) denote the most recent rebase step and define the accumulated decay as
\begin{equation}
\Gamma_t
= D_t D_{t-1} \cdots D_{t_{\mathrm{rb}}+1}.
\end{equation}
Between rebases, the logical key-side factor is therefore
\(U_t \shortequal \Gamma_t U_{t_{\mathrm{rb}}}\), while \(U_{t_{\mathrm{rb}}}\) remains unchanged in memory.
Because each \(D_t\) is scalar or diagonal, we instead absorb the accumulated decay into $q_t$ for output computation and into $a_t$ for the value correction in delta-rule models:
\begin{equation}
q_t^\top U_t
= (\Gamma_t q_t)^\top U_{t_{\mathrm{rb}}},
\qquad
U_{t-1}^\top a_t
= U_{t_{\mathrm{rb}}}^\top (\Gamma_{t-1} a_t).
\end{equation}
We incorporate the accumulated decay only when forming the merged history at each rebase, then reset the decay accumulator.

Lazy decay is applied only to \(U_t\).
Unlike \(U_t\), buffered keys are inserted at different steps and therefore require different accumulated decays.
Although scaling each new key by the inverse accumulated decay at its insertion step allows all buffered keys to share a single global decay factor, we found this rescaling to be numerically unstable when the accumulated decay becomes small.
A stable alternative is to retain the insertion-time decay for each buffered key, but for diagonal decay this requires an additional \(d_k\)-dimensional vector per key and largely eliminates the memory-traffic benefit.
We therefore decay \(K_t^{\mathrm{res}}\) explicitly at each step.

\subsection{Value-Subspace Recycling}
\label{app:subspace_recycling}
We provide the derivation and implementation details of the value-subspace recycling update in Section~\ref{sec:value-subspace-recycling}.
Recall the augmented factorization in \eqref{eq:augmented-rebase}, $M \shortequal [M_\parallel\;M_\perp]$ and $Z \shortequal [W\;Q]$.
As defined in \eqref{eq:recycled-subspace}, the subspace update obtained by one-step subspace iteration initialized from \(W\) is
\[
\Phi = \operatorname{orth}(GJ),
\qquad
\text{where} \ \
G = M^\top M
\ \ \text{and}\ \
J =
\begin{bmatrix}
I_r \\
0
\end{bmatrix}.
\]

\vspace{-1pt}
Using the block structure of \(M\),
\begin{equation}
GJ
=
\begin{bmatrix}
M_\parallel^\top M_\parallel\\
M_\perp^\top M_\parallel
\end{bmatrix}.
\end{equation}
When \(M_\parallel^\top M_\parallel\) is nonsingular, \(GJ\) can be written as
\begin{equation}
GJ
=
\begin{bmatrix}
I_r\\
S
\end{bmatrix}
(M_\parallel^\top M_\parallel),
\end{equation}
where \(S\) satisfies
\begin{equation}
S(M_\parallel^\top M_\parallel)
=
M_\perp^\top M_\parallel.
\end{equation}
Because right multiplication by the nonsingular matrix
\(M_\parallel^\top M_\parallel\) does not change the column space,
\begin{equation}
\operatorname{col}(GJ)
=
\operatorname{col}
\begin{bmatrix}
I_r\\
S
\end{bmatrix},
\end{equation}
which gives the block formulation in \eqref{eq:recycle-solve}.

In practice, when solving $ S(M_\parallel^\top M_\parallel) \shortequal M_\perp^\top M_\parallel $, the coefficient matrix $A \shortequal M_\parallel^\top M_\parallel$ can be rank-deficient or ill-conditioned.
We therefore use the diagonally loaded matrix
\begin{equation}
A_\epsilon
=
A + \epsilon \alpha I_r,
\qquad
\alpha
=
\max\left(\frac{\operatorname{tr}(A)}{r},\,1\right),
\end{equation}
with \(\epsilon \shortequal 10^{-4}\)
(corresponding to \(\lambda \shortequal \epsilon\alpha\) in Section \ref{sec:value-subspace-recycling}),
and solve
\begin{equation}
SA_\epsilon
=
M_\perp^\top M_\parallel
\end{equation}
using a Cholesky factorization of $A_\epsilon$ followed by two triangular solves.
This yields a regularized approximation to the one-step subspace-iteration update that remains well-defined even when \(A\) is rank-deficient.

With the resulting $S$, we construct the subspace update $\Phi$ as
\begin{equation}
\Phi =
\begin{bmatrix}
I_r \\
S
\end{bmatrix} N,
\end{equation}
where \(N \in \mathbb{R}^{r\times r}\) is a normalization matrix satisfying
\(\Phi^\top \Phi \shortequal I_r\).
Since
\[
\Phi^\top \Phi
=
N^\top (I_r + S^\top S) N,
\]
we compute the Cholesky factorization
\begin{equation}
I_r + S^\top S = LL^\top
\end{equation}
and set \(N \shortequal L^{-\top}\).
This normalization ensures \(\Phi^\top \Phi \shortequal I_r\), reducing the orthonormalization to a Cholesky factorization.
Together, the block formulation and Cholesky normalization avoid the materialization of the squared-Gram matrix \(J^\top G^2J\) and its associated numerical sensitivity during orthonormalization.
Instead, \(N\) is computed from \(I_r+S^\top S\), which is positive definite even when \(S\) is rank-deficient.

Substituting the normalized basis $\Phi$ into the factor update in \eqref{eq:recycled-factors} gives
\begin{equation}
U'
= M\Phi
=
(M_\parallel + M_\perp S)N,
\qquad
W'
= Z\Phi
=
(W + QS)N.
\end{equation}
Without diagonal loading,
the block solve in \eqref{eq:recycle-solve} can be viewed as a least-squares problem:
\[ S^\top = \arg\min_X \left\| M_\perp - M_\parallel X \right\|_F^2.\]
Thus, \(S^\top\) gives the least-squares coefficients for approximating \(M_\perp\) using \(M_\parallel\), which in turn determine how the new value-side directions \(Q\) are incorporated into $W'$ through \(W+QS\).

Overall, given the augmented factors $M$ and $Z$, the subspace update requires only the block products involving \(M_\parallel\) and \(M_\perp\), two \(r\times r\) Cholesky
factorizations, and triangular solves, without materializing the full \((r+p)\times(r+p)\) Gram matrix or performing an SVD.

\subsection{FastRebase Decoding Algorithm}
\label{app:fastrebase_algorithm}

Algorithm~\ref{alg:fastrebase_decoding} summarizes one FastRebase decoding step, combining the hybrid-state recurrence (Appendix~\ref{app:hybrid_recurrence}) with value-subspace recycling (Appendix~\ref{app:subspace_recycling}).
The algorithm applies to each compressed head at its calibrated rank.
Uncompressed heads follow the deferred-update procedure described in Section~\ref{sec:rank-calibration}.
For simplicity, \(\widetilde v_t\) denotes the value appended to the residual buffer: \(\widetilde v_t \shortequal v_t\) for decay-only models and the corrected value defined in~\eqref{eq:delta-value-correction-factorized} for GDN.
In Algorithm~\ref{alg:fastrebase_decoding}, $|K|$ denotes the number of associations stored in $K$.

\vspace{-5pt}
\begin{algorithm}[h]
\caption{One FastRebase decoding step for a single compressed head.}
\label{alg:fastrebase_decoding}
\textbf{Input:} Calibrated rank $r$, rebase interval $p$, residual keep size $\ell$\par
\textbf{Input:} Hybrid state $(U,W,K^{\mathrm{res}},V^{\mathrm{res}})$ with lazy-decay accumulator $\Gamma$\par
\textbf{Input:} Current decoding inputs $q_t,k_t,\widetilde v_t$ and $D_t$\par
\begin{enumerate}
  \setlength{\itemsep}{0pt}
  \setlength{\parsep}{0pt}
  \renewcommand{\labelenumi}{\footnotesize\arabic{enumi}:}
  \item $\Gamma \gets D_t\Gamma$
  \item $K^{\mathrm{res}} \gets \left[D_tK^{\mathrm{res}}\;\;k_t\right]$
  \item $V^{\mathrm{res}} \gets [V^{\mathrm{res}}\;\;\widetilde v_t]$
  \item $\widehat{o}_t \gets W\!\left(U^\top(\Gamma q_t)\right) + V^{\mathrm{res}} \!\left((K^{\mathrm{res}})^\top q_t\right)$
  \item \textbf{if} $|K^{\mathrm{res}}| = p+\ell$ \textbf{then}
    \item \hspace*{1.5em}$[K^{\mathrm{old}}\;\;K^{\mathrm{keep}}] \gets K^{\mathrm{res}}$ \hfill $\triangleright$~{$|K^{\mathrm{old}}|=p,\;|K^{\mathrm{keep}}|=\ell$}
    \item \hspace*{1.5em}$[V^{\mathrm{old}}\;\;V^{\mathrm{keep}}] \gets V^{\mathrm{res}}$
    \item \hspace*{1.5em}$P \gets W^\top V^{\mathrm{old}}$
    \item \hspace*{1.5em}$E \gets V^{\mathrm{old}}-WP$
    \item \hspace*{1.5em}$(Q,R) \gets \operatorname{QR}(E)$
    \item \hspace*{1.5em}$M_\parallel \gets \Gamma U + K^{\mathrm{old}}P^\top$
    \item \hspace*{1.5em}$M_\perp \gets K^{\mathrm{old}}R^\top$
    \item \hspace*{1.5em}$A \gets M_\parallel^\top M_\parallel$
    \item \hspace*{1.5em}$\alpha \gets \max\!\left(\operatorname{tr}(A)/r,\,1\right)$
    \item \hspace*{1.5em}$A_\epsilon \gets A+\epsilon\alpha I_r$ \hfill $\triangleright$~{$\epsilon = 10^{-4}$}
    \item \hspace*{1.5em}Solve $SA_\epsilon = M_\perp^\top M_\parallel$ for $S$ \hfill $\triangleright$~{Cholesky solve}
    \item \hspace*{1.5em}Factorize $I_r + S^\top S = LL^\top$ \hfill $\triangleright$~{Cholesky factorization}
    \item \hspace*{1.5em}$N \gets L^{-\top}$
    \item \hspace*{1.5em}$U \gets (M_\parallel+M_\perp S)N$
    \item \hspace*{1.5em}$W \gets (W+QS)N$
    \item \hspace*{1.5em}$K^{\mathrm{res}} \gets K^{\mathrm{keep}}$
    \item \hspace*{1.5em}$V^{\mathrm{res}} \gets V^{\mathrm{keep}}$
    \item \hspace*{1.5em}$\Gamma \gets I$
  \item \textbf{end if}
  \item \textbf{return} $\widehat{o}_t,\, (U,W,K^{\mathrm{res}},V^{\mathrm{res}}),\, \Gamma$
\end{enumerate}
\end{algorithm}

\vspace{-5pt}

\section{Experimental Details}
\label{app:experimental_details}

\vspace{-5pt}

\paragraph{Model Checkpoints.}
We evaluate four pretrained 1.3B linear attention models using the publicly available checkpoints listed in Table~\ref{tab:model_checkpoints}.
These checkpoints were pretrained with a 2K-token context.

\begin{table}[ht]
\vspace{-14pt}
\caption{Pretrained model checkpoints used in our experiments.}
\label{tab:model_checkpoints}
\begin{center}
\small
\begin{tabular}{ll}
\toprule
Model & Checkpoint \\
\midrule
GLA      & \texttt{fla-hub/gla-1.3B-100B} \\
HGRN2    & \texttt{fla-hub/hgrn2-1.3B-100B} \\
Mamba2   & \texttt{state-spaces/mamba2-1.3b} \\
GDN      & \texttt{m-a-p/1.3B-100B-GatedDeltaNet-pure} \\
\bottomrule
\end{tabular}
\end{center}
\vspace{-10pt}
\end{table}

\paragraph{Tasks.}
For language modeling, we report word-level perplexity on the WikiText-2 test split, evaluated over non-overlapping 2,048-token windows.
For zero-shot evaluation, we use
LAMBADA \citep{paperno2016lambada},
PIQA \citep{bisk2020piqa},
HellaSwag \citep{zellers2019hellaswag},
WinoGrande \citep{sakaguchi2020winogrande},
ARC-Easy/Challenge \citep{clark2018arc},
and BoolQ \citep{clark2019boolq}.
In Table~\ref{tab:quality_ablation_full},
acc\_n denotes length-normalized accuracy.
For the recall-intensive evaluation, we use the six tasks from \citet{arora2024just}:
DROP \citep{dua2019drop},
FDA \citep{arora2023language},
NQ \citep{kwiatkowski2019natural},
SQuAD \citep{rajpurkar2018squad},
SWDE \citep{lockard2019openceres},
and TriviaQA \citep{joshi2017triviaqa}.

\paragraph{AdaptiveRebase.}
AdaptiveRebase uses the same residual keep size $\ell$, rebase interval $p$, rank floor, and rank cap as FastRebase in Section~\ref{sec:experiments}.
Since AdaptiveRebase already performs an SVD at every rebase to determine the $\eta$-energy rank, leaving heads whose ranks exceed the cap uncompressed would not avoid the SVD cost.
We therefore truncate ranks at the cap to retain the efficiency benefits of the hybrid-state recurrence.
In addition, we use an energy-retention target $\eta$ shared across heads so that AdaptiveRebase operates without offline calibration.
Unlike offline rank calibration, which estimates the retained energy once from dense recurrent states, AdaptiveRebase repeatedly estimates it from previously compressed states.
We therefore use a higher energy-retention target ($\eta \shortequal 0.999$) than in the offline-calibration ablation to mitigate excessive rank reduction.
When replacing online rank selection with offline rank calibration in Table~\ref{tab:fastrebase_ablation}, we use a global target of $\eta \shortequal 0.997$.
The resulting rank profile is also used by the fixed-subspace and subspace-recycling variants.

\paragraph{Fixed Subspace.}
We construct a fixed value-side subspace that minimizes normalized reconstruction error over the dense calibration states for a given rank.
For head $h$, let $H_{h,n}$ denote the dense recurrent state for calibration sequence $n$.
We form the normalized Gram matrix
\[
    G_h^\mathrm{cal} =
    \frac{1}{N}\sum_{n=1}^{N}
    \frac{H_{h,n}^{\top} H_{h,n}}
         {\lVert H_{h,n} \rVert_F^2},
\]
and set $W_h^{\mathrm{fixed}}$ to the leading $r_h$ eigenvectors of $G_h^{\mathrm{cal}}$, where $r_h$ is the calibrated rank for head $h$ under the global target $\eta \shortequal 0.997$.
The normalization prevents calibration sequences with larger state norms from dominating the shared subspace, consistent with the normalized energy used for rank calibration.
During inference, $W_h^{\mathrm{fixed}}$ remains unchanged: at each rebase, the older buffered values are projected onto this fixed subspace and their orthogonal components are discarded.

\paragraph{DeltaLog and KVBuffer.}
KVBuffer~\citep{zou2026kvbuffer} and DeltaLog~\citep{lin2026deltalog} both propose deferred updates to dense recurrent states.
During decoding, KVBuffer merges deferred updates through a batched state update separate from the linear-attention recurrence, whereas DeltaLog integrates dense-state write-back into the recurrence at each merge step.
Since neither method has a publicly available implementation, we implement DeltaLog on top of FLA as our deferred-update baseline, using its integrated merge to read the dense state only once at each merge step.
To validate our implementation, we measure kernel-level performance under the GDN kernel configuration used in the DeltaLog paper: 32 heads, a head dimension of 128, batch size 128, and a merge interval of 8.
Our implementation achieves a speedup of 1.543$\times$ on an H100 GPU, similar to the 1.57$\times$ reported in the DeltaLog paper on an H200 GPU.
For the evaluation in Table~\ref{tab:prior_comparison}, we use a merge interval of 16, which yields the best performance among 8, 16, and 32 on an H100 GPU at batch size 128.

\paragraph{DRRQR.}
DRRQR~\citep{nazari2026key} selects a subset of the $d_k$ channels by applying strong rank-revealing QR factorization to Q/K activations collected from calibration samples.
Following the official implementation~\citep{nazari2026drrqrcode}, we calibrate DRRQR on 128 sequences of 2,048 tokens sampled from FineWeb-Edu~\citep{penedo2024fineweb}.
In Table~\ref{tab:prior_comparison}, we evaluate two configurations with 25\% and 50\% of the $d_k$ channels removed.
In both cases, we follow the original paper's settings and use the official implementation to perform LoRA-based recovery fine-tuning (RFT) on 32K sequences of 2,048 tokens.

The evaluation script in the official implementation sets the maximum sequence length for WikiText-2 to 10,000 tokens.
Under this setting, we obtain perplexities of 17.30 and 16.34 for DRRQR 50\% before and after RFT, respectively, reproducing the values of 17.3 and 16.3 reported in the original paper.
In contrast, the dense baseline perplexity reported in the original paper (16.8) is consistent with our result at 2,048 tokens (16.83).
In our comparison, we evaluate the dense baseline and all compressed models at the same 2,048-token setting.
For reference, at 10,000 tokens, FastRebase also achieves a perplexity of 15.57, nearly the same as the dense baseline (15.56), whereas DRRQR after RFT yields higher perplexity at both pruning ratios (15.82 for 25\% and 16.34 for 50\%).

\section{Rank Calibration}
\label{app:rank_calibration}

\subsection{Effect of Per-Head Rank Allocation}
\label{app:rank_allocation}

The calibrated rank profile assigns different ranks across heads according to their singular value energy distributions.
To isolate the effect of per-head rank allocation, we use a global energy-retention target of $\eta \shortequal 0.997$ and compress all heads, truncating required ranks at the cap, as in the subspace-recycling variant in Table~\ref{tab:fastrebase_ablation}.
We compare the resulting per-head rank profile with a uniform profile of comparable mean rank.
As shown in Table~\ref{tab:rank_allocation}, the per-head profile achieves slightly higher zero-shot accuracy and lower WikiText-2 perplexity across all models, despite using lower mean ranks.
The accuracy gains are more pronounced on recall-intensive tasks, ranging from 4.4 to 7.3 percentage points.
These results show that per-head rank allocation better preserves model quality than uniform allocation.

\begin{table}[ht]
\caption{Effect of per-head rank allocation on model quality at $\eta \shortequal 0.997$.
For each model, the uniform profile assigns every head the ceiling of the mean calibrated rank.
Ppl, Acc., and Recall denote WikiText-2 perplexity, average zero-shot accuracy, and average accuracy on the six recall-intensive tasks, respectively.}
\label{tab:rank_allocation}
\begin{center}
\small
\setlength{\tabcolsep}{3.5pt}
\begin{tabular}{l cccc cccc}
\toprule
& \multicolumn{4}{c}{Per-head}
& \multicolumn{4}{c}{Uniform} \\
\cmidrule(lr){2-5}\cmidrule(lr){6-9}
Model
& Mean $r$ & ppl $\downarrow$ & Acc.\ $\uparrow$ & Recall $\uparrow$
& Mean $r$ & ppl $\downarrow$ & Acc.\ $\uparrow$ & Recall $\uparrow$ \\
\midrule
GLA      & 27.31 & 17.78 & 50.47 & 28.37 & 28.00 & 18.66 & 50.36 & 22.09 \\
HGRN2    & 20.60 & 17.25 & 52.14 & 24.69 & 21.00 & 17.88 & 52.12 & 20.32 \\
Mamba2   & 10.76 & 13.33 & 59.38 & 32.81 & 11.00 & 13.92 & 59.10 & 25.50 \\
GDN      & 37.83 & 16.91 & 59.71 & 33.77 & 38.00 & 17.48 & 59.64 & 27.15 \\
\bottomrule
\end{tabular}
\end{center}
\end{table}

\subsection{Effect of Selective Compression and Per-Head Targets}
\label{app:selective_perhead}

Recall-intensive tasks can be sensitive to information loss from state compression and are therefore well suited for examining the effects of selective compression and per-head energy-retention targets (Section~\ref{sec:rank-calibration}).
Starting from the subspace-recycling variant in Table~\ref{tab:fastrebase_ablation} with a global energy-retention target of $\eta \shortequal 0.997$, we add these two components sequentially and evaluate both retrieval accuracy and recurrent-state traffic.

As shown in Table~\ref{tab:selective_perhead}, the global target setting ($\eta \shortequal 0.997$) degrades retrieval accuracy relative to the dense baselines on all four models.
Selective compression reduces this degradation on all models by keeping heads whose required ranks exceed the cap uncompressed.
This indicates that truncating required ranks at the cap is one of the main causes of retrieval degradation.
However, this change increases state traffic on all models except HGRN2, where accuracy recovery remains limited.
Adding per-head energy-retention targets $\eta_h$ further improves retrieval accuracy for HGRN2, Mamba2, and GDN, while reducing state traffic for all models.
These results show that per-head targets enable more effective rank allocation across heads than a global target.

\begin{table}[ht]
\caption{Effect of selective compression and per-head targets on retrieval accuracy and recurrent-state traffic.
Recall denotes average accuracy on the six recall-intensive tasks, and traffic is relative to the dense baseline.}
\label{tab:selective_perhead}
\begin{center}
\small
\setlength{\tabcolsep}{4pt}
\begin{tabular}{l c cc cc cc}
\toprule
& Dense
& \multicolumn{2}{c}{$\eta=0.997$}
& \multicolumn{2}{c}{+ Selective}
& \multicolumn{2}{c}{+ Per-head $\eta_h$} \\
\cmidrule(lr){2-2}\cmidrule(lr){3-4}\cmidrule(lr){5-6}\cmidrule(lr){7-8}
Model & Recall & Recall & Traffic & Recall & Traffic & Recall & Traffic \\
\midrule
GLA      & 31.22 & 28.37 & 12.8\% & 31.22 & 14.7\% & 30.66 & 13.2\% \\
HGRN2    & 26.98 & 24.69 & 30.4\% & 25.60 & 30.4\% & 26.80 & 29.0\% \\
Mamba2   & 39.68 & 32.81 & 36.2\% & 37.80 & 36.9\% & 39.31 & 32.9\% \\
GDN      & 37.45 & 33.77 & 21.9\% & 37.41 & 26.0\% & 37.54 & 22.7\% \\
\bottomrule
\end{tabular}
\end{center}
\end{table}

\subsection{Calibrated Rank Profiles and State Size}
\label{app:rank_profile_state}

Table~\ref{tab:rank_profile_state} compares the rank profiles obtained under the global target setting ($\eta \shortequal 0.997$) and FastRebase in terms of the fraction of compressed heads, their mean rank, and the state size including the residual buffer.
FastRebase compresses 77--94\% of the heads, and the mean rank of compressed heads is lower than under the global target setting.
This is because heads whose required ranks exceed the cap remain uncompressed, while heads with short memory lengths are assigned lower targets than the global target.
As a result, despite leaving some heads uncompressed, FastRebase reduces state size for all four models relative to the global target setting while improving retrieval accuracy (Table~\ref{tab:selective_perhead}).

\begin{table}[ht]
\caption{Rank profiles and state sizes under the global target $\eta \shortequal 0.997$ and FastRebase.
Comp.\ denotes the fraction of compressed heads, and mean $r$ denotes their mean rank.
State size includes the residual buffer and is relative to the dense baseline.}
\label{tab:rank_profile_state}
\begin{center}
\small
\setlength{\tabcolsep}{4pt}
\begin{tabular}{l c ccc ccc}
\toprule
\multirow{2}{*}{\raisebox{-0.8ex}{Model}}
& Rank limit
& \multicolumn{3}{c}{Global $\eta \shortequal 0.997$}
& \multicolumn{3}{c}{FastRebase} \\
\cmidrule(lr){3-5}\cmidrule(lr){6-8}
& (cap) & Comp. & Mean $r$ & State size & Comp. & Mean $r$ & State size \\
\midrule
GLA      & 256 (96) & 100\% & 27.3 & 22.7\% & 92\% & 14.4 &  22.6\% \\
HGRN2    & 128 (64) & 100\% & 20.6 & 50.2\% & 91\% & 14.4 &  46.6\% \\
Mamba2   &  64 (32) & 100\% & 10.8 & 52.2\% & 94\% &  5.8 &  45.1\% \\
GDN      & 256 (96) & 100\% & 37.8 & 38.5\% & 77\% & 10.8 &  37.7\% \\
\bottomrule
\end{tabular}
\end{center}
\end{table}

\subsection{Effect of the Calibration Dataset}
\label{app:calibration_dataset}
We examine whether the calibrated rank profile and the resulting model quality depend on the choice of calibration dataset.
Using the same calibration setup as in Section~\ref{sec:experiments}, we construct rank profiles from FineWeb-Edu \citep{penedo2024fineweb} and compare them with the WikiText-2 profiles used for the FastRebase evaluation.
As shown in Table~\ref{tab:calibration_dataset}, the fraction of compressed heads differs by at most 1 percentage point and their mean rank by at most 0.9 between the two datasets, while the corresponding zero-shot accuracy and WikiText-2 perplexity remain largely unchanged.
These results indicate that the choice of calibration dataset has little effect on the rank profile or model quality.

\begin{table}[ht]
\caption{Effect of the calibration dataset on the rank profile and model quality of FastRebase.
Ppl and Acc. denote WikiText-2 perplexity and average zero-shot accuracy, respectively.}
\label{tab:calibration_dataset}
\begin{center}
\small
\setlength{\tabcolsep}{4pt}
\begin{tabular}{l cccc cccc}
\toprule
& \multicolumn{4}{c}{WikiText-2} & \multicolumn{4}{c}{FineWeb-Edu} \\
\cmidrule(lr){2-5}\cmidrule(lr){6-9}
Model & Comp. & Mean $r$ & ppl $\downarrow$ & Acc.\ $\uparrow$ & Comp. & Mean $r$ & ppl $\downarrow$ & Acc.\ $\uparrow$ \\
\midrule
GLA      & 92\% & 14.4 & 17.78 & 50.26 & 92\% & 13.9 & 17.78 & 50.27 \\
HGRN2    & 91\% & 14.4 & 17.22 & 52.16 & 92\% & 13.6 & 17.25 & 52.15 \\
Mamba2   & 94\% &  5.8 & 13.25 & 59.45 & 95\% &  5.7 & 13.29 & 59.46 \\
GDN      & 77\% & 10.8 & 16.85 & 59.75 & 77\% &  9.9 & 16.85 & 59.59 \\
\bottomrule
\end{tabular}
\end{center}
\end{table}

\FloatBarrier

\newpage

\section{Related Work}

\paragraph{Online Subspace Updates.}
Incremental SVD methods incorporate successive low-rank updates by augmenting the orthonormal bases of the current factorization and solving a smaller decomposition problem \citep{brand2002incremental,brand2006fast}.
Our adaptive-rank rebase follows a similar augmentation strategy, but linear-attention state transitions generally do not preserve the orthonormality of the key-side basis.
Directly maintaining the recurrent state in SVD form would therefore require reorthogonalizing the transformed key-side basis after each state transition.
We instead leave the key-side factor unconstrained and maintain an orthonormal value-side basis, allowing state transitions to be absorbed into the key-side factor without reorthogonalization.
Building on this formulation, FastRebase determines per-head ranks through offline calibration and replaces the SVD-based subspace update with value-subspace recycling.
This update is based on a one-step subspace iteration warm-started from the previous basis, similar to the power iterations used in streaming PCA~\citep{mitliagkas2013memory}.
We exploit the block structure of the augmented factorization to implement this update efficiently on GPUs using small linear solves and Cholesky normalization (Section~\ref{sec:value-subspace-recycling}, Appendix~\ref{app:subspace_recycling}).

\paragraph{Context Compression for Autoregressive Decoding.}
The growing key--value (KV) cache of Transformer-based language models has motivated a broad range of inference-time compression approaches, including token eviction \citep{zhang2023h2o,liu2023scissorhands,li2024snapkv} and quantization
\citep{liu2024kivi,hooper2024kvquant,he2024zipcache}.
A complementary line of work exploits redundancy along the feature dimension through low-rank representations.
Eigen Attention performs attention in a reduced subspace \citep{saxena2024eigen}, while Palu and LoRC apply low-rank factorizations to the key and value projection matrices to cache lower-dimensional representations \citep{chang2025palu,zhang2024lorc}.
MatryoshkaKV instead learns orthogonal projections with adaptive compression rates across layers and heads \citep{lin2025matryoshkakv}.
These low-rank compression methods determine their low-rank factorizations or projection subspaces before inference and keep them fixed at runtime.
In contrast, OjaKV adapts the projection subspaces online to account for sequence-dependent variation in key and value representations \citep{zhu2026ojakv}.
However, the additional cost of online subspace updates leads to higher decoding latency than the full-KV baseline in their experiments.

Unlike Transformers, which maintain a token-wise KV cache, linear-attention models summarize context into a fixed-size recurrent state.
Prior work reduces recurrent-state size through static pruning, such as removing channels along the shared key--query dimension \(d_k\) \citep{nazari2026key}.
\citet{sun2026state} observe differences in effective rank across heads and propose pruning some high-rank heads based on rank and norm statistics.
In contrast, our experiments show that truncating the required ranks of high-rank heads at the cap is one of the main causes of retrieval degradation (Appendix~\ref{app:selective_perhead}).
Rather than removing heads, FastRebase uses per-head energy distributions and decay statistics to determine compression ranks and keeps heads whose required ranks exceed the cap uncompressed.
Moreover, observations of per-head rank characteristics alone do not determine whether a fixed rank profile is sufficient under repeated online compression, or whether the subspace can also be fixed.
Indeed, Table~\ref{tab:fastrebase_ablation} shows that fixing the rank profile offline while retaining online subspace updates preserves model quality, whereas fixing the subspace as well substantially degrades it.

Other approaches reduce recurrent-state writes through deferred dense-state updates or materialization while leaving the state itself uncompressed and retaining the dense-state read cost \citep{zou2026kvbuffer,lin2026deltalog}.
In contrast, FastRebase maintains the evolving recurrent state itself in a hybrid low-rank representation and adapts its subspace online.
This reduces both recurrent-state computation and memory traffic by performing state updates and output computation directly on the compressed representation.
To our knowledge, FastRebase is the first method to demonstrate end-to-end decoding speedups for linear attention models through online low-rank compression of recurrent states.

\newpage

\section{Additional Quality Results}
\label{app:quality_results}

\paragraph{Detailed Zero-Shot Results.}
Table~\ref{tab:quality_ablation_full} provides the detailed results corresponding to the quality comparison and ablation in Table~\ref{tab:fastrebase_ablation}.
The fixed-subspace variant substantially degrades zero-shot accuracy across the evaluated models, with particularly large drops on LAMBADA.
In contrast, offline rank calibration and subspace recycling introduce only small changes in accuracy across individual zero-shot tasks.
The final FastRebase configuration also maintains near-dense accuracy across these tasks.

\begin{table*}[ht]
\caption{Detailed zero-shot results and WikiText-2 perplexity for the quality comparison and ablation in Table~\ref{tab:fastrebase_ablation}.}
\label{tab:quality_ablation_full}
\begin{center}
\small
\setlength{\tabcolsep}{2.8pt}
\def\rankindent{0.64em}
\def\branchindent{1.28em}
\begin{tabular}{llccccccccc}
\toprule
\multirow{2}{*}{Model} & \multirow{2}{*}{Method} &
Wiki. &
LMB. &
PIQA &
Hella. &
Wino. &
ARC-e &
ARC-c &
BoolQ &
Avg. \\
& &
ppl $\downarrow$ &
acc $\uparrow$ &
acc\_n $\uparrow$ &
acc\_n $\uparrow$ &
acc $\uparrow$ &
acc\_n $\uparrow$ &
acc\_n $\uparrow$ &
acc $\uparrow$ &
$\uparrow$ \\
\midrule
\multirow{6}{*}{GLA}
& Dense
& 17.69 & 46.03 & 70.73 & 48.89 & 53.43 & 48.78 & 27.73 & 57.86 & 50.49 \\
\addlinespace[2pt]
& AdaptiveRebase
& 17.77 & 46.11 & 70.62 & 48.87 & 53.04 & 48.70 & 27.30 & 57.74 & 50.34 \\
& \hspace{\rankindent}+ Rank calibration
& 17.76 & 46.03 & 70.67 & 48.98 & 53.28 & 48.65 & 27.73 & 57.86 & 50.46 \\
& \hspace{\branchindent}+ Fixed subspace
& 26.26 & 9.43 & 69.04 & 45.03 & 53.67 & 45.16 & 26.28 & 57.92 & 43.79 \\
& \hspace{\branchindent}+ Subspace recycling
& 17.78 & 46.03 & 70.73 & 48.86 & 53.59 & 48.78 & 27.47 & 57.80 & 50.47 \\
\addlinespace[2pt]
& FastRebase
& 17.78 & 45.68 & 70.51 & 48.81 & 53.83 & 48.78 & 27.22 & 56.97 & 50.26 \\
\cmidrule(lr){1-11}
\multirow{6}{*}{HGRN2}
& Dense
& 16.97 & 50.20 & 70.95 & 51.73 & 53.67 & 52.10 & 28.16 & 60.09 & 52.41 \\
\addlinespace[2pt]
& AdaptiveRebase
& 17.24 & 50.01 & 70.62 & 51.73 & 53.28 & 52.06 & 28.33 & 59.60 & 52.23 \\
& \hspace{\rankindent}+ Rank calibration
& 17.15 & 50.26 & 70.84 & 51.74 & 52.57 & 52.31 & 28.24 & 59.63 & 52.23 \\
& \hspace{\branchindent}+ Fixed subspace
& 21.64 & 23.62 & 68.93 & 46.91 & 51.54 & 48.82 & 27.05 & 58.20 & 46.44 \\
& \hspace{\branchindent}+ Subspace recycling
& 17.25 & 50.05 & 70.73 & 51.70 & 52.33 & 52.31 & 28.33 & 59.51 & 52.14 \\
\addlinespace[2pt]
& FastRebase
& 17.22 & 50.34 & 70.46 & 51.80 & 52.33 & 52.02 & 28.33 & 59.82 & 52.16 \\
\cmidrule(lr){1-11}
\multirow{6}{*}{Mamba2}
& Dense
& 13.19 & 64.68 & 73.67 & 59.80 & 60.54 & 60.44 & 33.53 & 63.52 & 59.45 \\
\addlinespace[2pt]
& AdaptiveRebase
& 13.36 & 64.72 & 73.50 & 59.81 & 60.77 & 59.97 & 33.45 & 63.30 & 59.36 \\
& \hspace{\rankindent}+ Rank calibration
& 13.29 & 64.95 & 73.50 & 59.86 & 60.93 & 60.40 & 33.19 & 63.06 & 59.41 \\
& \hspace{\branchindent}+ Fixed subspace
& 17.38 & 27.52 & 72.69 & 55.75 & 58.72 & 57.37 & 32.51 & 55.87 & 51.49 \\
& \hspace{\branchindent}+ Subspace recycling
& 13.33 & 64.56 & 73.72 & 60.00 & 60.62 & 60.31 & 33.53 & 62.94 & 59.38 \\
\addlinespace[2pt]
& FastRebase
& 13.25 & 64.58 & 73.12 & 59.87 & 61.64 & 60.14 & 33.36 & 63.46 & 59.45 \\
\cmidrule(lr){1-11}
\multirow{6}{*}{GDN}
& Dense
& 16.83 & 51.48 & 74.10 & 60.19 & 61.64 & 67.55 & 40.61 & 61.53 & 59.59 \\
\addlinespace[2pt]
& AdaptiveRebase
& 16.92 & 51.27 & 73.99 & 60.24 & 61.72 & 67.76 & 40.53 & 61.38 & 59.56 \\
& \hspace{\rankindent}+ Rank calibration
& 16.88 & 51.47 & 74.27 & 60.13 & 61.72 & 67.59 & 40.61 & 61.68 & 59.64 \\
& \hspace{\branchindent}+ Fixed subspace
& 19.57 & 27.61 & 72.58 & 57.41 & 60.38 & 64.90 & 38.57 & 59.45 & 54.41 \\
& \hspace{\branchindent}+ Subspace recycling
& 16.91 & 51.48 & 74.21 & 60.23 & 62.12 & 67.68 & 40.70 & 61.53 & 59.71 \\
\addlinespace[2pt]
& FastRebase
& 16.85 & 51.68 & 73.99 & 60.19 & 62.27 & 67.63 & 40.70 & 61.77 & 59.75 \\
\bottomrule
\end{tabular}
\end{center}
\end{table*}

\begin{figure*}[ht]
\centering
\includegraphics[width=1.00\linewidth]{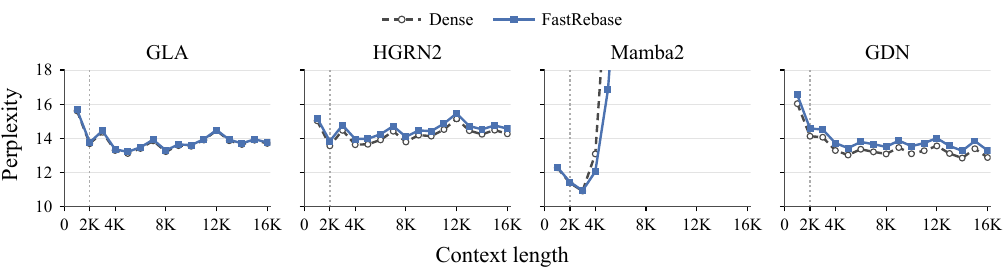}
\vspace{-5pt}
\caption{Position-wise perplexity on 64 sequences of 16K tokens from PG-19, computed over non-overlapping 1K-token intervals.
For Mamba2, values exceeding the y-axis limit are not shown.}
\label{fig:pg19_positionwise}
\end{figure*}

\paragraph{Position-Wise PG-19 Perplexity.}
To further examine local quality variations with context length, we report position-wise perplexity on PG-19 in Figure~\ref{fig:pg19_positionwise}.
We partition each sequence into non-overlapping 1K-token intervals and compute perplexity within each interval; thus, each point reflects language-modeling quality within the corresponding interval rather than cumulatively over all preceding tokens as in Figure~\ref{fig:pg19_cumulative}.
The position-wise results show that FastRebase closely tracks the dense baseline across all positions for GLA, while HGRN2 and GDN exhibit modest gaps that remain relatively stable with context length.
Across all models, FastRebase increases position-wise perplexity by at most 3.5\% over the dense baselines in every 1K-token interval.
As discussed in Section~\ref{sec:eval_long_and_recall}, the dense Mamba2 baseline exhibits a sharp increase in perplexity beyond its training context.
Overall, the position-wise results are consistent with the cumulative trends in Figure~\ref{fig:pg19_cumulative}.

\FloatBarrier

\paragraph{Detailed Results on Recall-Intensive Tasks.}
Table~\ref{tab:retrieval_full} provides the per-task results corresponding to the recall-intensive evaluation in Table~\ref{tab:retrieval_2k}.
The global target setting ($\eta \shortequal 0.997$) degrades average retrieval accuracy on all four models (Appendix~\ref{app:selective_perhead}), with particularly large drops on FDA and SWDE.
FastRebase substantially reduces these gaps while maintaining near-dense accuracy on the remaining tasks.

\begin{table}[ht]
\caption{Detailed accuracy results on the six recall-intensive tasks~\citep{arora2024just}.
Global $\eta \shortequal 0.997$ denotes the global target setting in Appendix~\ref{app:selective_perhead}. TQA denotes TriviaQA.}
\label{tab:retrieval_full}
\begin{center}
\small
\setlength{\tabcolsep}{4pt}
\begin{tabular}{llccccccc}
\toprule
Model & Method & DROP & FDA & NQ & SQuAD & SWDE & TQA & Avg. \\
\midrule
\multirow{3}{*}{GLA}
& Dense                         & 18.74 & 24.43 & 22.43 & 35.30 & 30.46 & 55.98 & 31.22 \\
& Global $\eta \shortequal 0.997$ & 19.65 & 13.26 & 20.27 & 34.67 & 27.09 & 55.27 & 28.37 \\
& FastRebase                    & 18.88 & 22.89 & 22.14 & 34.43 & 30.55 & 55.09 & 30.66 \\
\cmidrule(lr){1-9}
\multirow{3}{*}{HGRN2}
& Dense                         & 19.50 & 12.53 & 18.97 & 32.89 & 23.06 & 54.92 & 26.98 \\
& Global $\eta \shortequal 0.997$ & 19.12 &  6.54 & 17.29 & 32.08 & 19.21 & 53.91 & 24.69 \\
& FastRebase                    & 19.12 & 11.44 & 18.85 & 33.15 & 23.24 & 54.98 & 26.80 \\
\cmidrule(lr){1-9}
\multirow{3}{*}{Mamba2}
& Dense                         & 21.99 & 35.42 & 28.19 & 42.06 & 47.24 & 63.15 & 39.68 \\
& Global $\eta \shortequal 0.997$ & 21.23 & 17.26 & 24.23 & 40.61 & 31.49 & 62.03 & 32.81 \\
& FastRebase                    & 21.80 & 36.33 & 27.91 & 41.69 & 45.27 & 62.86 & 39.31 \\
\cmidrule(lr){1-9}
\multirow{3}{*}{GDN}
& Dense                         & 22.52 & 39.24 & 24.77 & 40.28 & 33.27 & 64.63 & 37.45 \\
& Global $\eta \shortequal 0.997$ & 22.18 & 27.07 & 22.74 & 39.50 & 27.09 & 64.04 & 33.77 \\
& FastRebase                    & 23.10 & 40.15 & 24.74 & 40.31 & 32.43 & 64.51 & 37.54 \\
\bottomrule
\end{tabular}
\end{center}
\end{table}

\clearpage
\section{Additional Performance Results}
\label{app:performance_results}

\paragraph{AdaptiveRebase Latency Breakdown.}
Table~\ref{tab:adaptive_breakdown} further breaks down the rebase overhead of AdaptiveRebase reported in Table~\ref{tab:exact_ro_cost}.
Across all four models, the SVD computation accounts for 77.5--88.0\% of the total rebase latency, with smaller contributions from matrix multiplications, QR factorization, and the remaining operations.
These results show that the large AdaptiveRebase overhead is dominated by the online SVD, which FastRebase replaces with value-subspace recycling.

\begin{table}[ht]
\caption{Latency breakdown (ms) of periodic rebasing in AdaptiveRebase over 64 decoding steps at batch size 128 on an H100 GPU.}
\label{tab:adaptive_breakdown}
\begin{center}
\small
\begin{tabular}{lrrrrrr}
\toprule
Model & Matmul & QR & Other & SVD & Total & SVD (\%) \\
\midrule
GLA      &  29.40 & 19.33 &  25.99 &  257.22 &  331.94 & 77.5 \\
HGRN2    &  35.54 & 21.08 &  33.04 &  658.30 &  747.96 & 88.0 \\
Mamba2   & 172.84 & 90.94 & 120.80 & 1767.07 & 2151.65 & 82.1 \\
GDN      &  48.65 & 19.95 &  46.74 &  644.99 &  760.33 & 84.8 \\
\bottomrule
\end{tabular}
\end{center}
\end{table}

\paragraph{Detailed Batch-Wise Performance.}
Table~\ref{tab:batchwise} reports the end-to-end decoding speedups of FastRebase across batch sizes shown in Figure~\ref{fig:systems_scaling}.
The speedups increase with batch size for all four models, as linear-attention recurrence accounts for a larger fraction of decoding latency at larger batch sizes (Section~\ref{sec:batched-decoding-bottleneck}).
At batch size 512, FastRebase achieves end-to-end decoding speedups of 1.85--3.60$\times$ across the four models.

\begin{table}[ht]
\caption{FastRebase end-to-end decoding speedups relative to the dense baselines across batch sizes on an H100 GPU.}
\label{tab:batchwise}
\begin{center}
\small
\begin{tabular}{lccccc}
\toprule
\multirow{2}{*}{\raisebox{-0.8ex}{Model}} & \multicolumn{5}{c}{Batch size} \\
\cmidrule(lr){2-6}
& 32 & 64 & 128 & 256 & 512 \\
\midrule
GLA      & 1.37$\times$ & 1.78$\times$ & 2.39$\times$ & 3.10$\times$ & 3.60$\times$ \\
HGRN2    & 1.15$\times$ & 1.28$\times$ & 1.49$\times$ & 1.72$\times$ & 1.85$\times$ \\
Mamba2   & 1.36$\times$ & 1.61$\times$ & 1.88$\times$ & 2.10$\times$ & 2.25$\times$ \\
GDN      & 1.18$\times$ & 1.39$\times$ & 1.70$\times$ & 2.05$\times$ & 2.34$\times$ \\
\bottomrule
\end{tabular}
\end{center}
\end{table}

\end{document}